\documentclass[10pt,twocolumn,letterpaper]{article}

\usepackage[pagenumbers]{cvpr}

\usepackage{tcolorbox,needspace,fancyvrb}
\tcbuselibrary{breakable}
\usepackage{graphicx}
\usepackage{xcolor}
\usepackage{colortbl}
\usepackage{booktabs}

\definecolor{cvprblue}{rgb}{0.21,0.49,0.74}
\usepackage[pagebackref,breaklinks,colorlinks,allcolors=cvprblue]{hyperref}
\usepackage{booktabs}
\usepackage{multirow}
\usepackage{makecell}
\usepackage{pifont}
\usepackage{graphicx}
\usepackage{tikz}
\usepackage{colortbl}

\definecolor{codexBg}{HTML}{EAF1FA}
\definecolor{claudeBg}{HTML}{F9EEE6}
\definecolor{openCodeBg}{HTML}{EAF4EE}

\definecolor{harnessCodex}{HTML}{EAF1FA}
\definecolor{harnessClaude}{HTML}{F8EDE5}
\definecolor{harnessOpenCode}{HTML}{E9F3EE}

\DeclareRobustCommand{\cmark}{%
  \textcolor{green!50!black}{\ding{51}}}

\DeclareRobustCommand{\xmark}{%
  \textcolor{red!75!black}{\ding{55}}}

\DeclareRobustCommand{\pmark}{%
  \tikz[baseline=-0.55ex,scale=0.115]{%
    \fill[gray!58] (0,1) arc (90:270:1) -- cycle;
    \draw[gray!58,line width=0.75pt] (0,0) circle (1);}}
\usepackage{tabularx,ragged2e,array}
\tcbuselibrary{breakable,skins}
\newcolumntype{Y}{>{\RaggedRight\arraybackslash}X}
\newcolumntype{L}[1]{>{\RaggedRight\arraybackslash}p{#1}}
\newcommand{\lead}[1]{\noindent\textbf{#1}\enspace}
\newcommand{\panel}[3]{\begin{minipage}[t]{#1\linewidth}\centering\vspace{0pt}
 #2\par
 \vspace{2pt}{\footnotesize\strut #3}\end{minipage}}
\newcommand{\pair}[2]{\par\noindent\begin{minipage}[t]{.482\linewidth}#1\end{minipage}\hfill
 \begin{minipage}[t]{.482\linewidth}#2\end{minipage}\par}
\newcommand{\stagerow}[3]{#1 & \texttt{#2} & #3 \\}
\newcommand{\taskid}[1]{{\normalfont\ttfamily\footnotesize #1}}

\newcommand{\evalname}{See2Work}
\title{\raisebox{-0.28\height}{\includegraphics[height=1.9em]{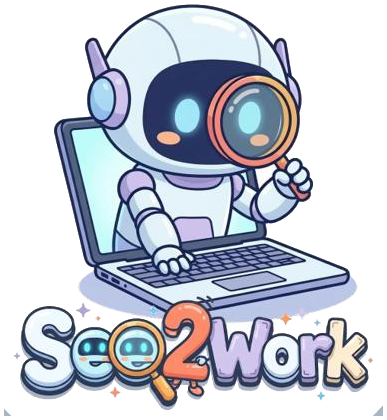}}\hspace{0.25em}\evalname: Benchmarking Working Agents in Realistic Visual Workspaces}

\input{see2work_authors}

\begin{document}
\addtocontents{toc}{\protect\setcounter{tocdepth}{-1}}

\twocolumn[{%
    \renewcommand{\twocolumn}[1][]{#1}%
    \maketitle
    \begin{minipage}{\textwidth}
    \centering
    \includegraphics[width=\textwidth]{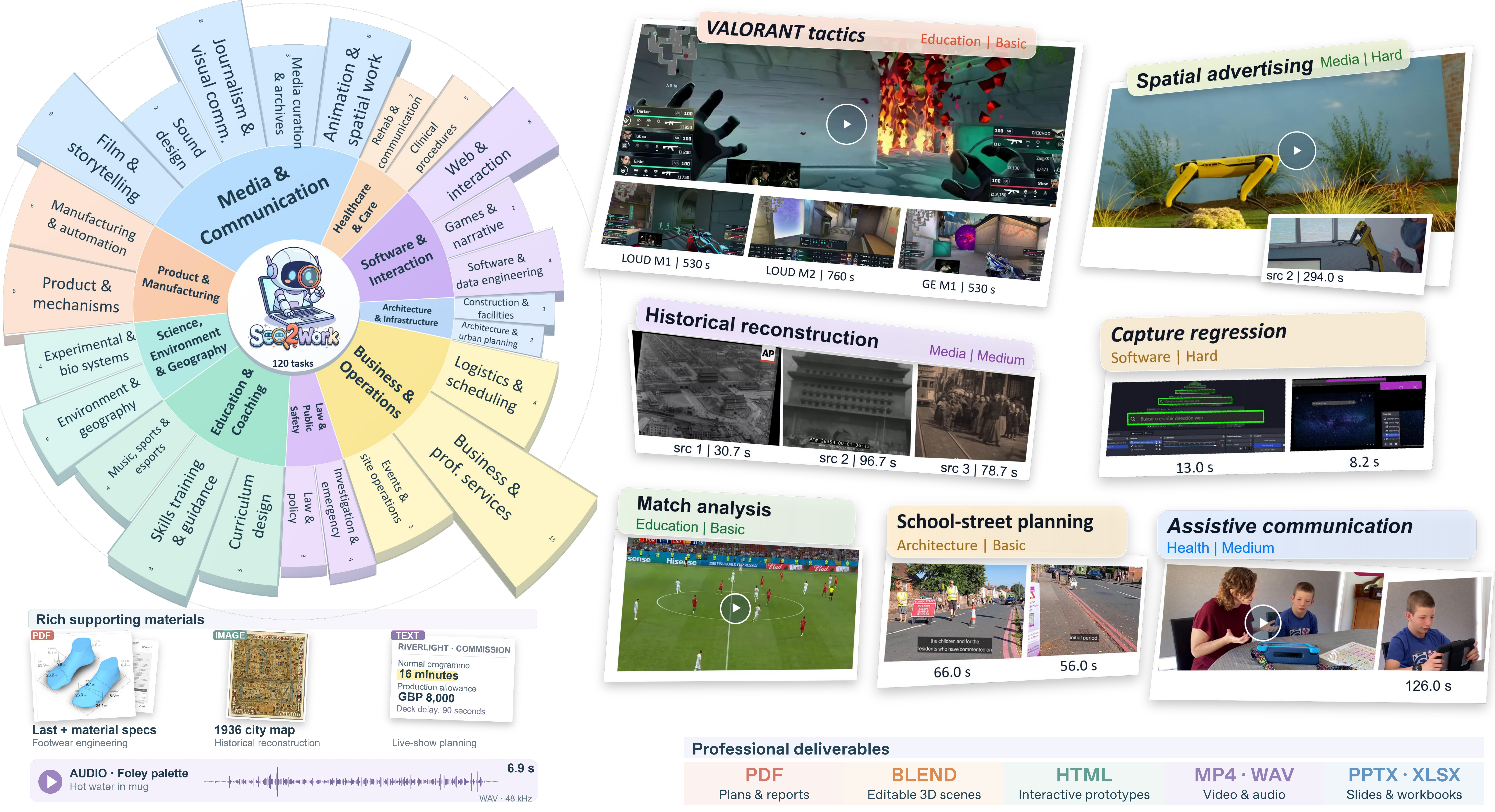}
    \captionof{figure}{%
        \textbf{Overview of \evalname{}.}
        Across 120 tasks in nine occupational domains and 24 scenarios (left), agents must turn image or video observations into professional judgments and usable deliverables. Representative task materials (right) illustrate these demands at different difficulty levels. The supporting materials and output formats below show what this work involves, from reports and editable projects to interactive prototypes and audiovisual productions.
    }
    \label{fig:showcase}
\end{minipage}
    \vspace{10pt}
}]
\begin{figure*}[!t]
    \centering
    \includegraphics[
        width=\textwidth,
        trim=0bp 0bp 0bp 10bp,
        clip
    ]{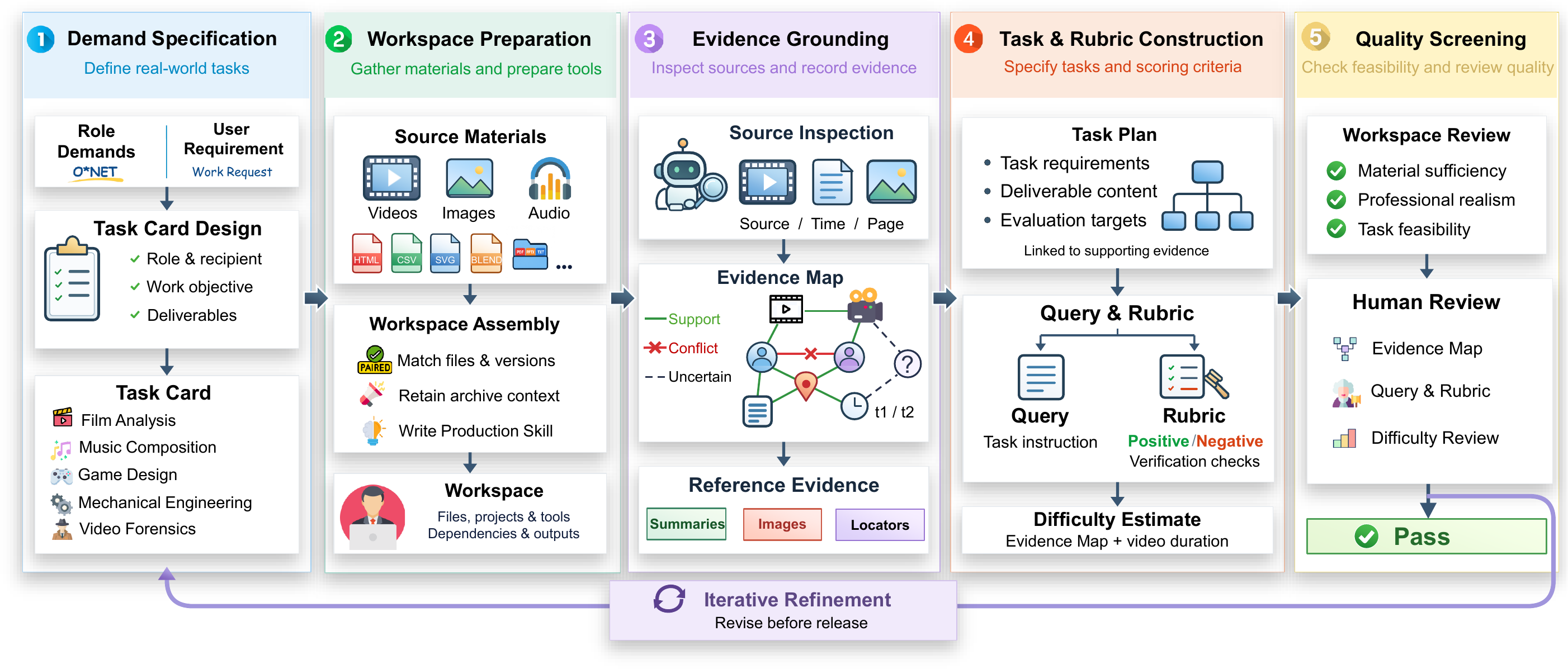}
    \caption{\textbf{Task construction pipeline of \evalname{}.}
    Occupational demands and user needs guide task cards and workspace preparation. We inspect these materials to build an evidence map whose nodes anchor individual findings to source locations and whose edges record relationships that support or constrain professional judgments. The map informs a shared task plan linking evidence, requirements, deliverable content, and assessment criteria for both the public query and private rubric. Human review checks their consistency, evidential support, professional realism, and offline feasibility, and guides revisions before release. The map fragment is schematic.
    }
    \label{fig:pipeline}
\end{figure*}
\begin{abstract}
AGI holds the promise of freeing people from the burden of work. Working agents offer a path toward that goal, but real work demands more than interpreting a single input or generating a fluent response. Agents must reconcile multiple materials, carry decisions across stages, and produce structured deliverables that satisfy professional requirements. We introduce See2Work, a benchmark of 120 visual working tasks across nine occupational domains and 24 scenarios. The tasks connect observations from images and videos to professional judgments and usable work products. Our construction pipeline begins with occupational demands, assembles realistic workspaces, and inspects their materials to build evidence maps. These maps ground task design, public queries, and grading rubrics, with human review of the evidence, assignments, and assessment criteria. Each task also provides a production skill tailored to its workflow. Evaluation focuses on final artifacts through validity checks, content assessment, and dual-agent verification of functionality, with independent adjudication by a stronger model when judgments disagree. Across nine model--harness configurations, rubric pass rates range from 46.3\% to 68.9\%, while only 2.5\%--11.7\% of tasks satisfy every criterion. These results reveal a substantial gap between partial fulfillment and complete delivery of professional work.
\end{abstract}

\section{Introduction}
\label{sec:intro}

\begin{table*}[!t]
  \centering

  \providecommand{\cmark}{\textcolor{green!50!black}{\ding{51}}}
  \providecommand{\xmark}{\textcolor{red!75!black}{\ding{55}}}
  \providecommand{\evalname}{SEE2Work}
  \providecommand{\pmark}{%
    \tikz[baseline=-0.55ex,scale=0.115]{%
      \fill[gray!58] (0,1) arc (90:270:1) -- cycle;
      \draw[gray!58,line width=0.75pt] (0,0) circle (1);}}

  \caption[Comparison of agent benchmarks.]{%
    \textbf{Comparison of agent benchmarks.}
    Rubric Judge = rubric-based scoring; Agentic Eval. = autonomous evaluator
    tool use to verify artifacts (\cmark\ yes, \xmark\ no).
    For capability columns: \cmark\ explicit demand,
    \protect\pmark\ narrower coverage, \xmark\ outside scope.
    Narr.\ = long-range narrative reasoning; S-T = spatiotemporal grounding;
    Recon.\ = evidence reconciliation; V-Judg.\ = vision-grounded judgment;
    L-H = long-horizon work; Art.\ = native artifact production.}
  \label{tab:agent-benchmark-comparison}

  \renewcommand{\arraystretch}{1.05}
  \setlength{\tabcolsep}{3.2pt}

  \newcommand{\tableOneWidth}[2]{%
    \begingroup
    \sbox{0}{#1}%
    \makebox[\wd0][c]{#2}%
    \endgroup}

  \newcommand{\tableOneInputWidth}{\shortstack[l]{%
    \makecell{\textbf{Avg. input}\\\textbf{video duration}}\\
    3.2 min\textsuperscript{*}}}

  \newcommand{\tableOneOutputWidth}{\shortstack[l]{%
    \textbf{Output Types}\\
    Office files, media, CAD\\
    Memos, workbooks, logs\\
    Reports, slides, scripts\\
    Docs, email, calendars\\
    Code, reports, tickets\\
    Puzzle completion\\
    Goal states, CSS fixes\\
    Web state, text answers\\
    Office files, media, settings\\
    Web state, video Q\&A\\
    Reports, videos, 3D models}}

  \resizebox{\textwidth}{!}{%
  \begin{tabular}{l
    >{\kern18pt}c<{\kern-18pt}
    >{\kern9pt}c<{\kern-9pt}
    cccccc}
    \toprule

    \multirow{2}{*}{\textbf{Benchmark}}
    & \multirow{2}{*}{%
        \tableOneWidth{\tableOneInputWidth}{\textbf{Rubric Judge}}}
    & \multirow{2}{*}{%
        \tableOneWidth{\tableOneOutputWidth}{\textbf{Agentic Eval.}}}
    & \multicolumn{3}{c}{%
        \tableOneWidth
          {\textbf{Reasoning over visual evidence}}
          {\textbf{Visual reasoning}}}
    & \multicolumn{3}{c}{%
        \tableOneWidth
          {\textbf{Turning evidence into professional work}}
          {\textbf{Professional work}}} \\

    \cmidrule(lr){4-6}\cmidrule(l){7-9}

    & &
    & \tableOneWidth
        {{\small\makecell{Long-range\\Narrative\\Reasoning}}}
        {{\small Narr.}}
    & \tableOneWidth
        {{\small\makecell{Spatiotemporal\\Grounding}}}
        {{\small S-T}}
    & \tableOneWidth
        {{\small\makecell{Visual\\Evidence\\Reconciliation}}}
        {{\small Recon.}}
    & \tableOneWidth
        {{\small\makecell{Vision-grounded\\Professional\\Judgment}}}
        {{\small V-Judg.}}
    & \tableOneWidth
        {{\small\makecell{Long-horizon\\Professional\\Work}}}
        {{\small L-H}}
    & \tableOneWidth
        {{\small\makecell{Native\\Artifact\\Production}}}
        {{\small Art.}} \\

    \midrule

    \rowcolor[HTML]{FDF2F2}
    \multicolumn{9}{l}{%
      \textbf{\textit{Working-agent benchmarks}}} \\

    GDPval~\cite{ICLR2026_290c2430}
      & \cmark & \xmark
      & \pmark & \pmark & \pmark & \pmark & \cmark & \cmark \\

    JobBench~\cite{li2026jobbench}
      & \cmark & \xmark
      & \xmark & \xmark & \pmark & \pmark & \cmark & \cmark \\

    Workspace-Bench~\cite{tang2026workspace}
      & \cmark & \cmark
      & \xmark & \xmark & \pmark & \pmark & \cmark & \cmark \\

    OfficeBench~\cite{wang2024officebench}
      & \xmark & \xmark
      & \xmark & \xmark & \pmark & \pmark & \cmark & \pmark \\

    TheAgentCompany~\cite{NEURIPS2025_0d744742}
      & \cmark & \xmark
      & \xmark & \xmark & \pmark & \pmark & \cmark & \cmark \\

    \midrule

    \rowcolor[HTML]{EEF9F0}
    \multicolumn{9}{l}{%
      \textbf{\textit{Visual-interaction benchmarks}}} \\

    ARC-AGI-3~\cite{foundation2026arc}
      & \xmark & \xmark
      & \xmark & \pmark & \xmark & \xmark & \pmark & \xmark \\

    VisualAgentBench~\cite{ICLR2025_eea71dc5}
      & \xmark & \xmark
      & \xmark & \cmark & \pmark & \pmark & \pmark & \pmark \\

    VisualWebArena~\cite{koh-etal-2024-visualwebarena}
      & \xmark & \xmark
      & \xmark & \pmark & \pmark & \xmark & \pmark & \xmark \\

    OSWorld~\cite{NEURIPS2024_5d413e48}
      & \xmark & \xmark
      & \xmark & \pmark & \pmark & \pmark & \pmark & \pmark \\

    VideoWebArena~\cite{ICLR2025_5b555804}
      & \xmark & \xmark
      & \pmark & \pmark & \pmark & \xmark & \pmark & \xmark \\

    \midrule

    \rowcolor{violet!8}
    \textbf{\evalname{} (ours)}
      & \cmark & \cmark
      & \cmark & \cmark & \cmark & \cmark & \cmark & \cmark \\

    \bottomrule
  \end{tabular}%
  }

  \vspace{-4mm}
\end{table*}

A central ambition of artificial general intelligence (AGI) is to build agents that can take on meaningful work on behalf of people. In professional settings, completing a request often requires more than producing a plausible answer. An agent must identify relevant information across multiple materials, resolve dependencies between them, make decisions over a sustained workflow, and deliver a structured work product that another person can use~\cite{ICLR2026_290c2430,tang2026workspace}. We refer to systems pursuing such outcomes as \emph{working agents}. Advances in multimodal models, tool use, and agent systems have made the individual capabilities increasingly accessible~\cite{pmlr-v202-driess23a,NEURIPS2023_6dcf277e,yao2023react,fang2026videodeepresearchnextgenerationmultimodaldeepresearch,zhao2026videoseekerincentivizinginstancelevelvideo}. Evaluating their combination requires tasks that preserve the evidence, constraints, and deliverables of real work.

Professional-work benchmarks emphasize complementary goals: GDPval evaluates economically valuable deliverables~\cite{ICLR2026_290c2430}, JobBench studies work people want to delegate~\cite{li2026jobbench}, and Workspace-Bench examines cross-file dependencies~\cite{tang2026workspace}. MKA evaluates multi-file professional tasks with visual inputs and ablates image-viewing tool access~\cite{singh2026mka}. We focus on connecting image and video observations to dependent professional decisions and structured deliverables through evidence-grounded task construction and assessment. Table~\ref{tab:agent-benchmark-comparison} compares these benchmarks' coverage and evaluation emphases.

We call this setting \emph{visual working}. In visual design and film editing, observations inform both production decisions and assessment of the result. Agents must relate a textual commission to visual materials and keep perception, decision-making, and production aligned. Two construction challenges follow: assembling workspaces that support meaningful professional judgments, and defining rubrics that assess those judgments while accepting different valid solutions. A realistic request can exceed what its materials establish, while authentic files may lack the relationships needed for a coherent assignment. Explicit links between evidence, requirements, and assessment help keep the requested work feasible and its evaluation grounded.

We introduce \evalname{}, comprising 120 tasks across nine occupational domains and 24 scenarios. Our guiding principle is that evidence supporting a task requirement should also ground its assessment. Starting from O*NET-derived demands~\cite{onet}, task cards specify the role, recipient, objective, deliverables, and constraints. They guide workspace assembly, including visual sources, native files, references, and production tools. The resulting tasks span reports, audiovisual productions, editable projects, and interactive applications, connecting source interpretation to work products intended for professional use.

A construction agent inspects these materials to build an \emph{evidence map} of localized observations, source statements, inferences, and their relationships. A \emph{task plan} connects relevant evidence to requirements, deliverable content, and assessment targets, guiding both the public query and private rubric. Each task provides an individually written \emph{production skill} covering relevant operations without disclosing task-specific findings or answers. Human reviewers check the evidence map, query, and rubric for support, professional relevance, consistency, and acceptance of reasonable alternatives. Figure~\ref{fig:pipeline} summarizes the process.

Evaluation focuses on final artifacts. After file validation, judges selected by artifact type assess positive criteria for required achievements and negative criteria for specified errors. Two evaluation agents independently perform additional functionality checks. Reference summaries and images derived from the evidence map support assessment. A stronger model reassesses disagreements without receiving preceding judges' execution trajectories. All scored items contribute equally to criterion-level fulfillment and all-criteria task success. The evaluated agent's trajectory supports error analysis rather than scoring. This combines assessment of substantive content with verification that the submitted work can be inspected and used as requested.

Our contributions are threefold:
\begin{itemize}
    \item \textbf{Visual working as an evaluation setting.} We formulate professional workflows in which visual observations guide dependent decisions and shape structured, usable deliverables.

    \item \textbf{The \evalname{} benchmark.} We align occupational demands, workspaces, queries, and rubrics through evidence maps, task plans, and human review.

    \item \textbf{An empirical study of working agents.} We evaluate nine model--harness configurations on criterion-level fulfillment and complete task success, and analyze their trajectories to examine failures in professional delivery.
\end{itemize}
\section{Related Work}
\label{sec:related}

\subsection{From Visual Perception to Multimodal Agents}
\label{sec:related_visual}

Visual understanding benchmarks examine how models extract information and reason from visual inputs.
MMMU evaluates knowledge and reasoning over heterogeneous images, including diagrams, charts, and other domain-specific materials~\cite{Yue_2024_CVPR}.
Video-MME extends evaluation to video question answering across different durations and content domains, incorporating visual sequences and accompanying audio or subtitles~\cite{Fu_2025_CVPR}.
Together, these settings assess the perception, contextual interpretation, and temporal reasoning that visual work requires. Complementary work studies memory compression and retrieval for video understanding~\cite{wang2026streammeco,wang2026memforest}.

Interactive visual puzzles connect these abilities to exploration and action.
ARC-AGI-3 places agents in unfamiliar visual game environments where they must infer goals and environment dynamics from interaction, select actions, and adapt their strategies using feedback~\cite{foundation2026arc}.
Its emphasis is on learning how an environment works and acting effectively within it.
These tasks provide controlled settings for studying visual agency, including rule discovery, state tracking, and planning.
Visual Cipher Bench similarly tests rule discovery and multi-step reasoning through clues embedded in static images~\cite{hong2026visual}. Professional visual work introduces additional requirements: observations must support decisions across source files and tools, and the resulting analysis or creation must satisfy an occupational objective in the form of a usable deliverable.

\subsection{Working Agents}
\label{sec:related_working}

Working-agent benchmarks assess progress through completed work and the quality of its outputs.
GDPval grounds tasks in occupational needs and evaluates professional deliverables such as documents, presentations, and spreadsheets~\cite{ICLR2026_290c2430}.
GDPval-AA provides Artificial Analysis' independent evaluation framework for the GDPval dataset, assessing agents equipped with tools through comparisons of their deliverables~\cite{gdpvalaa}.
The Remote Labor Index (RLI) broadens this perspective to complete freelance projects, including multimodal and editable artifacts~\cite{mazeika2025remote}.
These benchmarks establish professional usefulness and completion of the requested work as central evaluation goals.

Related benchmarks examine both workflows and their outcomes. OSWorld 2.0 and Workflow-GYM assess long-horizon professional computer use~\cite{yuan2026osworld2,zhu2026workflow}, while WeaveBench evaluates artifacts alongside execution traces~\cite{li-etal-2026-weavebench}. LH-Bench grounds process rubrics in expert skills and separately assesses artifact quality~\cite{chandwani2026lh}. Kolab examines human–agent collaboration through predictions of adoption decisions and ratings of collaboration and output quality~\cite{hayati2026kolab}. DAYJOB evaluates healthcare and finance deliverables, including tasks whose decisive evidence is available only in images~\cite{finley2026dayjob}.

\evalname{} follows this deliverable-oriented perspective with a focus on vision-involved work across occupations.
O*NET-derived task seeds~\cite{onet} guide coverage, while real images, videos, and supporting files provide the basis for task queries and assessment criteria.
The benchmark brings visual understanding and interaction into workflows that produce reports, applications, Blender projects, edited media, and other professional outputs.
Its construction and evaluation are organized around whether agents use the available visual evidence to complete the requested work and deliver artifacts consistent with that evidence.

\section{Method}
\label{sec:method}

\evalname{} connects occupational demands to evidence-grounded assessment.
Section~\ref{sec:method-preliminaries} defines the task setting;
Section~\ref{sec:method-construction} describes workspace and query construction;
Section~\ref{sec:method-rubric} presents rubric generation and review;
and Section~\ref{sec:evaluation} details artifact validation, content assessment,
and agentic verification. Figure~\ref{fig:pipeline} summarizes the pipeline.

\subsection{Preliminaries}
\label{sec:method-preliminaries}

\paragraph{Working agent.}
Given a commission $q$ and a workspace $\mathcal{W}$, a working agent
$\pi$ carries out a sequence of actions to produce a structured
deliverable $Y_\pi$:
\begin{equation}
    \label{eq:working-agent}
    \pi: (q,\mathcal{W})
    \xrightarrow{a_1,\ldots,a_T} Y_\pi.
\end{equation}
The workspace includes source materials, native files and dependencies,
tools, an output directory, and the production skill. Actions inspect
materials, use tools, and create or revise artifacts based on preceding
observations. Multiple output files may jointly fulfill the commission.

\paragraph{Visual working task.}
A \emph{visual working task} requires observations from images or
videos to guide subsequent decisions and shape the final deliverable.
Let $\mathcal{X}$ denote the visual sources and $\mathcal{F}$ the
supporting files in the workspace. The defining dependency is
\begin{equation}
    \label{eq:visual-working}
    \mathcal{X}
    \xrightarrow{\mathrm{observe}} e_t
    \xrightarrow{\pi} a_t
    \longrightarrow \cdots \longrightarrow Y_\pi,
\end{equation}
where $e_t$ is a task-relevant observation. The agent selects $a_t$
using it together with the commission, supporting files, and prior
interactions, revisiting this dependency as it inspects sources and revises artifacts.

\subsection{Task Construction}
\label{sec:method-construction}

Task construction connects occupational goals to inspected source
materials before finalizing the assignment.

\paragraph{From occupational demands to workspaces.}
Starting from O*NET~\cite{onet} occupations, a \emph{task card} specifies
the professional role, recipient, objective, deliverables, and constraints.
It guides the organization of visual sources, native files, and supporting
references. We preserve provenance and verify files, tools, and offline
dependencies. Related but inapplicable materials may be retained to require
source selection. Each task receives an individually written
\emph{production skill} covering relevant operations, tools, and production
methods without disclosing task-specific observations, conclusions, or answers.

\paragraph{From source materials to an evidence map.}
A construction agent inspects the materials and builds a human-reviewed
\emph{evidence map}. Nodes record individual observations, source statements,
or inferences anchored to video intervals, pages, cells, or project objects.
Multiple nodes may originate from one file. Edges encode support, conflict,
interpretation, temporal order, and dependency, preserving the basis and
support boundaries of cross-source judgments.

\paragraph{From evidence to a human-reviewed query.}
A \emph{task plan} selects relevant findings and connects each requirement
to supporting evidence, expected deliverable content, and an assessment
target. Together with the task card, it guides a public query specifying
the professional context, requested work, outputs, and constraints.

Human reviewers check the query's professional relevance, clarity, and
feasibility from the exported workspace, revising unsupported requirements.
The query leaves observations and substantive decisions to the evaluated
agent; the evidence map and task plan remain private.

\paragraph{Initial difficulty.}
Initial difficulty is estimated from evidence-node count,
evidence-structure complexity, relation-edge count, and total video
duration, with respective weights of 25\%, 20\%, 25\%, and 30\%.
Counts include individual evidence nodes and all relation types.
Human reviewers check the assigned difficulty levels.

\subsection{Rubric Construction}
\label{sec:method-rubric}

We use GPT-6-Astra~\cite{openai2026gpt6astra} with \texttt{max} reasoning
to draft rubric criteria from the evidence map, task plan, and query.
Each item receives a binary verdict: \emph{met} or \emph{unmet}.
Human reviewers check evidential support, professional relevance, clarity,
and alignment with the assignment.

\paragraph{Positive and negative criteria.}
Positive criteria describe required achievements, such as a useful
comparison or justified production decision. Negative criteria identify
concrete errors, such as double-counting observations or presenting a
simulated outcome as a completed test. The sets are independently designed,
not generated by reversing the same requirement.
Each criterion identifies the artifact, evidence, and binary decision rule.
Negative criteria specify error conditions and acceptable alternatives;
sufficient inspection must establish that the error is absent. They earn
the same pass credit as positive criteria, without additional deductions.
Criteria are assigned to the corresponding deliverables.

\paragraph{Agentic checks and reference evidence.}
Independently scored \emph{agentic checks} supplement positive and negative
content criteria with operational tests, such as checking a web application's
filter. Relevant evidence-map information is organized into \emph{reference
evidence}, including summaries, reference images, and source locators,
provided to judges alongside the criteria and submitted artifacts.

\paragraph{Joint review and rubric calibration.}
Human reviewers jointly examine the evidence map, query, rubric, and
exported workspace for evidential support, alignment with requested
outcomes, and acceptance of valid alternatives. They revise overlapping
criteria and distinguish mechanical delivery specifications, content
judgments, and agentic checks. Rubric calibration refers to this human
review of assessment rules against the evidence map.

\evalname{} comprises 120 tasks across nine occupational domains and
24 scenarios, with deliverables including documents, spreadsheets,
presentations, audiovisual productions, native projects, and interactive
applications. Agents receive the query, workspace, and production skill.
Evidence maps, task plans, rubrics, and grading records remain outside
the agent-accessible workspace.
\begin{table*}[t]
\centering
\caption{
\textbf{Performance on visual working tasks.}
Overall rubric pass rate (RPR) measures the percentage of passed
rubric criteria pooled across tasks; domain columns report the same
metric within each domain.
All-pass measures the percentage of the 120 tasks for which every
rubric criterion passes.
All values are percentages, with higher values indicating better performance.
Colored bands distinguish agent harnesses.
The highest and second-highest distinct reported values in each column
are bold and underlined, respectively, including ties.
}

\label{tab:main-results}

\begingroup
\small
\setlength{\tabcolsep}{5pt}
\renewcommand{\arraystretch}{1.10}

\resizebox{0.92\textwidth}{!}{%
\begin{tabular}{@{}lrr@{\hspace{13pt}}*{9}{r}@{}}
\toprule
\multirow{2}{*}{\textbf{Model}}
  & \multicolumn{2}{c}{\textbf{Overall}}
  & \multicolumn{9}{c}{\textbf{Rubric Pass Rate by Domain} $\uparrow$} \\
\cmidrule(lr){2-3}
\cmidrule(l){4-12}
  & \textbf{RPR} $\uparrow$
  & \textbf{All-pass} $\uparrow$
  & \textbf{Media}
  & \textbf{Health}
  & \textbf{Soft.}
  & \textbf{Arch.}
  & \textbf{Bus.}
  & \textbf{Law}
  & \textbf{Edu.}
  & \textbf{Sci.}
  & \textbf{Prod.} \\
\midrule

\rowcolor{codexBg}[0pt][0pt]
\multicolumn{12}{@{}l@{}}{%
  \raisebox{-0.22ex}{\includegraphics[height=1.75ex]{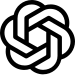}}
  \textbf{Codex CLI}} \\

\raisebox{-0.22ex}{\includegraphics[height=1.75ex]{assets/logos/openai_logo.png}} GPT-6-Astra~\cite{openai2026gpt6astra}
  & \underline{66.7}
  & \underline{10.0}
  & \textbf{79.0}
  & \underline{71.0}
  & \underline{68.0}
  & \underline{62.0}
  & \textbf{65.0}
  & \underline{57.0}
  & 65.0
  & \underline{71.0}
  & \textbf{68.0} \\

\raisebox{-0.22ex}{\includegraphics[height=1.75ex]{assets/logos/openai_logo.png}} GPT-6.1-Sol~\cite{openai2026gpt61sol}
  & 62.8
  & 7.5
  & 71.0
  & 65.0
  & 67.0
  & 54.0
  & 57.0
  & 50.0
  & \underline{69.0}
  & 64.0
  & 57.0 \\

\addlinespace[2pt]
\rowcolor{claudeBg}[0pt][0pt]
\multicolumn{12}{@{}l@{}}{%
  \raisebox{-0.22ex}{\includegraphics[height=1.75ex]{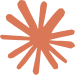}}
  \textbf{Claude Code}} \\

\raisebox{-0.22ex}{\includegraphics[height=1.75ex]{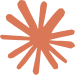}} Opus-5.5~\cite{anthropic2026opus55card}
  & \textbf{68.9}
  & \textbf{11.7}
  & \underline{76.0}
  & \textbf{75.0}
  & \textbf{72.0}
  & \textbf{64.0}
  & 60.0
  & \textbf{59.0}
  & \textbf{73.0}
  & \textbf{76.0}
  & \underline{67.0} \\

\raisebox{-0.22ex}{\includegraphics[height=1.75ex]{assets/logos/anthropic.png}} Sonnet-5~\cite{anthropic2026sonnet5card}
  & 46.3 & 2.5
  & 60.0 & 43.0 & 49.0 & 32.0 & 42.0 & 30.0 & 53.0 & 47.0 & 37.0 \\

\raisebox{-0.22ex}{\includegraphics[height=1.75ex]{assets/logos/anthropic.png}} Opus-4.8~\cite{anthropic2026opus48card}
  & 50.9 & 5.8
  & 63.0 & 48.0 & 55.0 & 42.0 & 48.0 & 28.0 & 55.0 & 51.0 & 49.0 \\

\addlinespace[2pt]
\rowcolor{openCodeBg}[0pt][0pt]
\multicolumn{12}{@{}l@{}}{%
  \raisebox{-0.22ex}{\includegraphics[height=1.75ex]{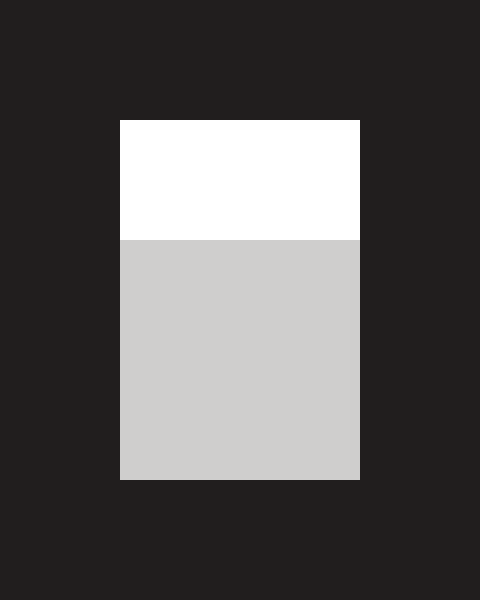}}
  \textbf{OpenCode}} \\

\raisebox{-0.22ex}{\includegraphics[height=1.75ex]{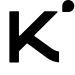}} Kimi-K3~\cite{team2026kimi}
  & 54.0 & 5.8
  & 66.0 & 45.0 & 55.0 & 39.0 & 53.0 & 43.0 & 59.0 & 48.0 & 55.0 \\

\raisebox{-0.22ex}{\includegraphics[height=1.75ex]{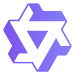}} Qwen-3.8-27B~\cite{qwen38}
  & 53.2 & 3.3
  & 62.0 & 53.0 & 61.0 & 42.0 & 49.0 & 51.0 & 55.0 & 46.0 & 52.0 \\

\raisebox{-0.22ex}{\includegraphics[height=1.75ex]{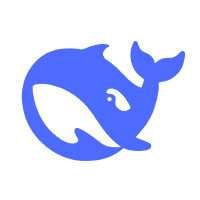}} DeepSeek-V4.1-Flash~\cite{xu2026deepseek}
  & 61.7
  & 5.0
  & 66.0
  & 68.0
  & 64.0
  & 55.0
  & \underline{61.0}
  & \textbf{59.0}
  & 63.0
  & 60.0
  & 55.0 \\

\raisebox{-0.22ex}{\includegraphics[height=1.75ex]{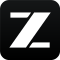}} GLM-5.3-Flash~\cite{zeng2026glm}
  & 53.9 & 2.5
  & 68.0 & 56.0 & 43.0 & 52.0 & 51.0 & 51.0 & 51.0 & 42.0 & 49.0 \\

\bottomrule
\end{tabular}%
}
\vspace{-5mm}
\endgroup
\end{table*}
\subsection{Evaluation Protocol}
\label{sec:evaluation}

Final deliverables undergo artifact validation, content assessment, and
agentic verification. All systems use identical tasks and fixed criteria.
The evaluated agent's trajectory supports subsequent error analysis,
not criterion scoring.

\paragraph{Artifact validation.}
Every required artifact must exist, parse, and open or render correctly.
Documents and slides must yield inspectable pages, audiovisual files
must decode, and interactive artifacts must load. We also verify explicit
mechanical specifications, such as page count, frame rate, and dimensions.
A confirmed submission-side validation failure in any required artifact
assigns zero credit to the task and skips subsequent evaluation.
Artifact validation does not add scored rubric items.

\paragraph{Content assessment.} We select content judges by artifact type. Qwen-3.5-Omni-Plus~\cite{team2026qwen3} evaluates audio artifacts, while GPT-6.1-Sol~\cite{openai2026gpt61sol} and Haiku 5.5~\cite{anthropic2026haiku55} independently evaluate all other artifacts. Each judge uses the query, reference evidence, and observations of the submitted artifacts to assign a binary verdict to each content criterion and identify supporting locations in the artifacts. Positive criteria are met when required achievements are demonstrated; negative criteria are met when inspection confirms the absence of specified errors, while allowing acceptable alternatives.

We use Qwen’s verdicts directly for audio artifacts. For all other artifacts, agreement between the two judges determines the verdict, and disagreements are independently adjudicated by GPT-6-Astra. The adjudicator uses the submission, task requirements, and reference evidence without receiving the preceding judges’ execution trajectories. Each content criterion contributes a single final binary verdict, regardless of the number of judges involved. These verdicts are combined with the agentic-check outcomes, with equal weight assigned to each scored item and complete task success requiring all items to pass.

\paragraph{Dual agentic verification.}
GPT-6.1-Sol in Codex and Haiku 5.5 in Claude Code independently operate
isolated submission copies, testing the same functionality explicitly
requested by the query.

The evaluators inspect the initial state, perform relevant actions,
and assess the resulting behavior without repairing the submission.
An agentic check passes when the observed behavior satisfies its stated
requirement. Agreement establishes the verdict. For disagreements,
GPT-6-Astra independently judges the functionality using the submission,
requirements, and reference evidence, without receiving either preceding
evaluator's execution trajectory.

\paragraph{Reporting metrics.}
We report two complementary metrics: \emph{Rubric Pass Rate}
(RPR) measures criterion-level fulfillment, while \emph{Task Success
Rate} (TSR), also reported as \emph{All-pass}, measures complete task
fulfillment. Positive criteria, negative criteria, and agentic checks
contribute equally. Each agentic check adds one item to the scoring denominator.

Let $N$ denote the number of evaluated tasks and $K_i$ the fixed
number of scored items for task $i$. Let $y_{ij} \in \{0,1\}$
indicate whether the $j$-th item of task $i$ passes. For a task that fails artifact validation, we assign
$y_{ij}=0$ to every item for reporting purposes, while retaining the
downstream evaluations as skipped. We compute
\begin{equation}
\label{eq:rubric-pass-rate}
\mathrm{RPR}
=
\frac{
\sum_{i=1}^{N}\sum_{j=1}^{K_i} y_{ij}
}{
\sum_{i=1}^{N} K_i
},
\end{equation}
and
\begin{equation}
\label{eq:task-success-rate}
\mathrm{TSR}
=
\frac{1}{N}
\sum_{i=1}^{N}
\mathbf{1}\!\left[
\sum_{j=1}^{K_i}y_{ij}=K_i
\right].
\end{equation}
RPR assigns equal weight to every scored item, whereas TSR counts
a task as successful only when all its items pass. Both metrics are
reported as percentages.
\section{Experiments}
\label{sec:experiments}

Our experiments examine how well working agents fulfill professional
commissions involving visual evidence on \evalname{}. We compare
criterion-level fulfillment and complete task success across occupational
domains, relate performance to existing benchmarks, and analyze delivery
failures. We also assess agreement between automated evaluation and
human judgments.

\subsection{Experimental Setup}
\label{sec:exp-setup}

\paragraph{Tasks and agent systems.}
We evaluate all 120 tasks across nine occupational domains.
Each agent receives the task query, workspace, and task-specific
production skill, while private rubrics and reference evidence remain
inaccessible. We evaluate GPT-6-Astra~\cite{openai2026gpt6astra} and GPT-6.1-Sol~\cite{openai2026gpt61sol} with Codex CLI;
Opus-5.5~\cite{anthropic2026opus55card}, Sonnet-5~\cite{anthropic2026sonnet5card}, and Opus-4.8~\cite{anthropic2026opus48card} with Claude Code; and Kimi-K3~\cite{	team2026kimi},
Qwen-3.8-27B~\cite{qwen38}, DeepSeek-V4.1-Flash~\cite{xu2026deepseek}, and GLM-5.3-Flash~\cite{zeng2026glm} with OpenCode.
The comparison unit is the complete model--harness configuration,
including its tools and execution policies. Differences therefore
reflect both model capabilities and harness behavior.

\paragraph{Execution settings.}
We perform one run per model--task pair. Each run has a two-hour
wall-clock limit and a maximum of 200 agent steps, terminating when
either limit is reached. We use each model's maximum supported context
window, with \texttt{default} reasoning effort for all the models.
Agents operate in isolated task workspaces with separate output
directories and receive the same source materials and production
guidance. These shared inputs and execution limits provide a common
setting while preserving each harness's tools and interaction policies.

\paragraph{Assessment.}
We follow Section~\ref{sec:evaluation} and report Rubric Pass Rate
(RPR) and Task Success Rate (TSR, labeled \emph{All-pass} in the tables).
All configurations use the same fixed criteria for each task, with
positive criteria, negative criteria, and agentic checks contributing
equally. For content assessment, Qwen-3.5-Omni-Plus evaluates audio artifacts, while GPT-6.1-Sol and Haiku 5.5 independently evaluate all other artifacts. Domain results apply the same pooled RPR
aggregation to tasks within each group. Scoring uses final deliverables;
execution trajectories support subsequent error analysis.
Within each domain, criteria are pooled across tasks rather than
averaging task scores or assigning equal weight to tasks.

\subsection{Main Results}
\label{sec:exp-main}

Table~\ref{tab:main-results} summarizes the results.
Opus-5.5 achieves the highest overall RPR at 68.9\%, followed by
GPT-6-Astra at 66.7\%, GPT-6.1-Sol at 62.8\%, and
DeepSeek-V4.1-Flash at 61.7\%. Kimi-K3, GLM-5.3-Flash, and
Qwen-3.8-27B achieve 54.0\%, 53.9\%, and 53.2\%, respectively,
while Opus-4.8 and Sonnet-5 achieve 50.9\% and 46.3\%.
The 22.6-percentage-point range indicates substantial variation in
criterion-level fulfillment across the evaluated systems.

\paragraph{Complete delivery remains difficult.}
RPR ranges from 46.3\% to 68.9\%, whereas All-pass ranges from
only 2.5\% to 11.7\%. Opus-5.5 leads both metrics, satisfying every
criterion on 14 of 120 tasks, followed by GPT-6-Astra on 12 tasks
(10.0\%) and GPT-6.1-Sol on nine (7.5\%). Thus, even the strongest
observed configuration leaves 106 tasks with at least one unmet
requirement. Its 2.2-point RPR advantage over GPT-6-Astra corresponds
to only two additional fully completed tasks.

A submission may satisfy many content and presentation requirements
while leaving other requested outcomes unresolved. RPR captures these
partial achievements, whereas All-pass requires all scored requirements
to be fulfilled within the same task. Their divergence identifies a
persistent gap between producing partially satisfactory work and
completing the full professional specification.

\paragraph{Criterion-level and task-level rankings differ.}
DeepSeek-V4.1-Flash ranks fourth in RPR but completes six tasks
(5.0\%). Kimi-K3 and Opus-4.8 each complete seven (5.8\%), despite
lower overall RPR. Qwen-3.8-27B completes four tasks (3.3\%), while
GLM-5.3-Flash and Sonnet-5 each complete three (2.5\%). Higher
aggregate fulfillment therefore does not necessarily yield more fully
satisfied commissions: passed criteria can be distributed across many
incomplete submissions. Reporting both metrics distinguishes these
outcomes rather than equating partial progress with complete delivery.
The contrast also cautions against interpreting a small RPR gain as an
equivalent improvement in complete delivery: its impact depends on
which requirements and tasks improve.

These rankings describe single-run observations. In particular,
GPT-6.1-Sol and DeepSeek-V4.1-Flash differ by 1.1 RPR points,
while Kimi-K3 and GLM-5.3-Flash differ by only 0.1 points.
Such small gaps do not establish a reliable separation between
configurations without repeated runs or uncertainty estimates.

\subsection{Domain-level Analysis}
\label{sec:exp-domains}

\paragraph{No system leads across all domains.}
Opus-5.5 leads Healthcare, Software, Architecture, Education, and
Science at 75.0\%, 72.0\%, 64.0\%, 73.0\%, and 76.0\%,
respectively, and ties with DeepSeek-V4.1-Flash in Law at 59.0\%.
GPT-6-Astra leads Media, Business, and Product at 79.0\%, 65.0\%,
and 68.0\%. Thus, Opus-5.5's overall lead coexists with stronger
Astra results in three domains and a shared Law lead with DeepSeek.
Opus-5.5 exceeds Astra by 8.0 points in Education, whereas Astra
leads Opus-5.5 by 5.0 points in Business. These differences show
that the strongest aggregate system need not be the strongest choice
for every professional setting.

\paragraph{Similar overall scores conceal domain differences.}
GPT-6.1-Sol and DeepSeek-V4.1-Flash differ by only 1.1 points in
overall RPR, but their domain profiles diverge. Sol leads by 6.0 points
in Education (69.0\% versus 63.0\%) and 4.0 points in Science
(64.0\% versus 60.0\%). DeepSeek leads by 9.0 points in Law
(59.0\% versus 50.0\%) and 4.0 points in Business (61.0\% versus
57.0\%). Domain-level reporting therefore reveals differences that
are obscured by aggregate scores.

The highest observed domain RPR ranges from 59.0\% in Law to
79.0\% in Media, with Architecture reaching 64.0\%.
These results identify settings with lower observed fulfillment but
do not isolate domain knowledge, source interpretation, or artifact
production, because domains differ in commissions and deliverables.
Further domain analysis is provided in the supplementary material (SM),
alongside occupational visual importance and wage-bill
statistics~\cite{onet,bls_oews} and the distribution of visual tasks
in AI-related freelance work~\cite{chin2026rebundling}.

\subsection{Relationship to Existing Benchmarks}
\label{sec:benchmark-correlation}

\begin{figure}[t]
  \centering
  \includegraphics[width=\linewidth]{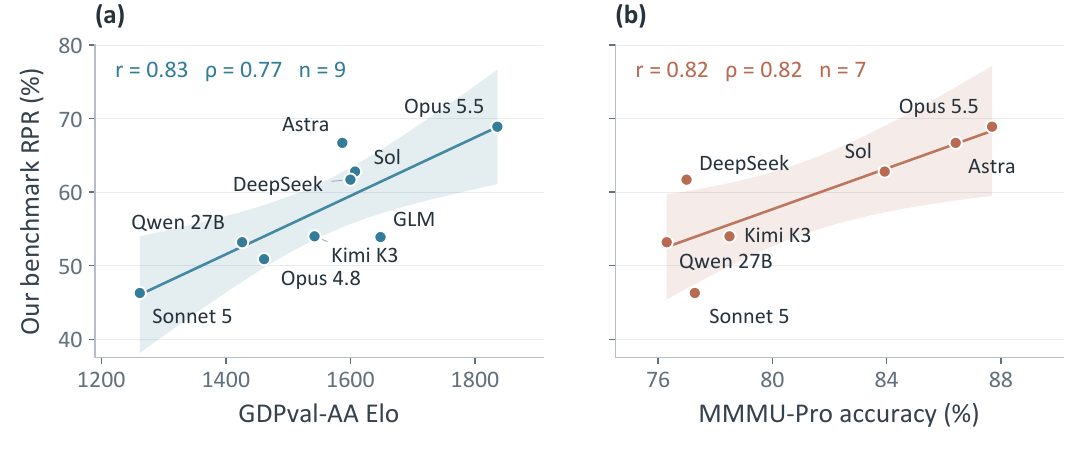}
  \caption{
  \textbf{Relationship to working-agent and visual benchmarks.}
  Our RPR versus GDPval-AA Elo (left) and MMMU-Pro accuracy (right).
  Each point represents one model; $r$ and $\rho$ denote Pearson and
  Spearman correlations. External efforts are selected post hoc per
  model and panel to maximize Spearman correlation, with Pearson
  correlation breaking ties. Lines show linear fits; shaded bands
  indicate pointwise 95\% confidence intervals for the fitted mean,
  conditional on the selected configurations and not adjusted for
  effort selection.
  }
  \label{fig:cross-benchmark-effort-selection}
\end{figure}

Figure~\ref{fig:cross-benchmark-effort-selection} relates our RPR to the
working-agent benchmark GDPval-AA~\cite{gdpvalaa} and the visual benchmark
MMMU-Pro~\cite{yue2025mmmu,aa2026mmmuprocorrelation}.
Both exhibit positive correlations: Pearson $r=0.83$ and Spearman
$\rho=0.77$ for GDPval-AA ($n=9$), and $r=0.82$ and $\rho=0.82$
for MMMU-Pro ($n=7$). These exploratory associations suggest shared
performance patterns with professional task execution and multimodal
understanding. Uniformly using the highest available public effort
also yields positive Pearson correlations of $0.75$ and $0.79$,
respectively.

The alignment nevertheless leaves meaningful differences between systems.
GLM-5.3-Flash scores strongly on GDPval-AA but falls below the fitted
RPR trend, whereas DeepSeek-V4.1-Flash exceeds the trend associated
with its MMMU-Pro score. These discrepancies illustrate complementary
coverage: \evalname{} assesses how visual evidence informs professional
decisions and completed deliverables, whose relative performance is
not fully captured by either existing benchmark. Task composition
and evaluation protocols may also contribute to these deviations.

\subsection{How Far Are We from Reliable Working Agents?}
\label{sec:exp-completion-gap}

\label{sec:exp-errors}

\begin{figure}[t]
  \centering
  \includegraphics[width=\linewidth]{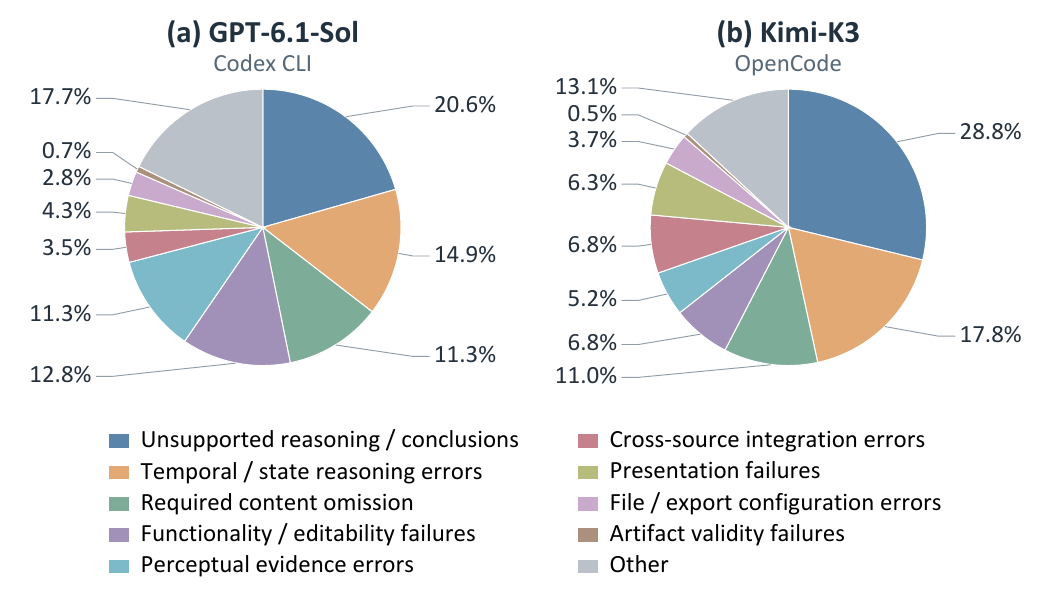}
  \caption{
  \textbf{Failure pattern distributions of GPT-6.1-Sol and Kimi-K3.}
  (a) GPT-6.1-Sol with Codex CLI. (b) Kimi-K3 with OpenCode.
  Percentages indicate each category's share of recorded errors within
  each system. Unclassified cases are grouped under \emph{Other}.
  }
  \label{fig:fail}
  \vspace{-5mm}
\end{figure}

Figure~\ref{fig:fail} summarizes recorded failure patterns for
GPT-6.1-Sol and Kimi-K3. The categories distinguish perceptual,
temporal or state, cross-source integration, and unsupported-reasoning
errors from content omissions, functionality failures, presentation
problems, and artifact validity failures. Unsupported reasoning or conclusions form the largest recorded error
category for both systems, accounting for 20.6\% of errors for
GPT-6.1-Sol and 28.8\% for Kimi-K3. Temporal or state reasoning
errors account for another 14.9\% and 17.8\%, respectively. This breakdown complements
aggregate scores by identifying which aspects of professional delivery
remain deficient. It also motivates assessing substantive content and
operational behavior separately: a readable artifact need not implement
the requested functionality or incorporate the required evidence.
Content assessment must verify consistency with source evidence,
while operational checks test whether requested features actually work;
either form of success alone leaves part of the commission unverified.

The percentages describe the composition of recorded errors within each
system, rather than the proportion of tasks affected. They should be
interpreted alongside overall fulfillment and cannot alone establish
absolute failure frequencies. The observed failures motivate requirement
tracking, artifact verification, and targeted revision before submission;
the current experiments do not test whether these interventions improve
complete delivery. Detailed error distributions and supporting analysis
are provided in SM.

\subsection{Evaluation Reliability}
\label{sec:exp-reliability}
The two judges agree on 88.3\% of rubric-level decisions before adjudication. Disagreements follow the procedure in Section 3.4. This comparison measures consistency between independent binary judgments and complements aggregate performance by examining the decisions underlying the scores. Human reviewers audit 559 rubric-level judgments across 30 tasks. Automated judgments agree with human assessment on 86.2\% of these decisions, providing an external check beyond inter-judge agreement. The remaining disagreements identify room to improve rubric interpretation and evidence verification. Because the comparisons involve different judgment sets, their percentages do not constitute a controlled comparison of judge quality. The human audit checks only the sampled decisions; its agreement rate does not directly estimate the correctness of every task-level All-pass outcome.

Together, these measurements support automated assessment while making its uncertainty visible. Agreement does not exclude shared biases or establish that small differences between configurations are stable. We therefore emphasize the broad gap between partial fulfillment and complete delivery, while treating closely matched rankings cautiously.
\section{Conclusion}

We introduce \evalname{}, a benchmark of 120 visual working
tasks across nine occupational domains and 24 scenarios.
It connects occupational demands and visual evidence to
human-reviewed rubrics and artifact-centered evaluation.
Across nine model--harness configurations, Opus-5.5 and
GPT-6-Astra achieve the strongest results, yet complete
delivery remains uncommon. These findings highlight the
need to combine visual grounding, sustained requirement
tracking, and artifact verification to produce reliable,
usable professional outcomes.
\section*{LLM Usage Statement}
LLMs were used to assist with language polishing,
grammatical corrections, and improving the clarity
of the manuscript. All research ideas, experimental
designs, analyses, and conclusions were developed
and verified by the authors. The authors take full
responsibility for the content of this paper.
\SeeTwoWorkAuthorInfo
{
    \small
    \bibliographystyle{ieeenat_fullname}
    \bibliography{main}
}

\clearpage
\begingroup
\captionsetup{hypcap=false,justification=raggedright,singlelinecheck=false}
\captionsetup[table]{position=above,skip=5pt}
\captionsetup[figure]{position=below,skip=5pt}
\onecolumn
\begin{center}
  \Large
  \textbf{See2Work: Benchmarking Working Agents in Realistic Visual Workspaces}\\[0.5em]
  Supplementary Material\\[1.0em]
\end{center}
\begingroup
\hypersetup{allcolors=black}
\tableofcontents
\endgroup
\clearpage
\twocolumn
\appendix
\addtocontents{toc}{\protect\setcounter{tocdepth}{2}}
\setcounter{figure}{0}
\setcounter{table}{0}
\renewcommand{\thefigure}{S\arabic{figure}}
\renewcommand{\thetable}{S\arabic{table}}
\renewcommand{\theHfigure}{supp.\arabic{figure}}
\renewcommand{\theHtable}{supp.\arabic{table}}
\raggedbottom
\section{From source evidence to a scored artifact}\label{sec:overview}
In one recorded run, a working agent inspected the ending of a film and then wrote a game clue that contradicted it. In another, revisiting a bridge-camera sequence changed the event register, notebook, and delivered reconstruction. This supplement follows both questions from task construction to the delivered files.

Two tasks illustrate the range of deliverables produced by GPT-6-Astra and Claude Opus~5.5. In the Blender node-tool task, the editable scene lets artists select individual objects and inspect their spatial arrangement from different angles. In the Foley sound design task, the finished video of \emph{Coffee Run} lets viewers hear how each sound effect is timed to the action on screen.

Sections~\ref{sec:domains}--\ref{sec:rubrics} give domain examples, task cards, and both criterion inventories. Sections~\ref{sec:analysis} and~\ref{sec:work} accompany the analyses in the main paper. Section~\ref{sec:supp_prompt} gives the instructions used to describe each stage.

\subsection{What the solver can see}
A task card names the occupational role, recipient, objective, deliverables, and constraints. It guides the selection of recordings, references, and native project files. The solver receives a query, an offline workspace, and a task-specific production skill. The skill describes operations a solver may need without disclosing what it should find in a particular source.

On the author side, an evidence node records a finding and its location. The same recording can support several nodes. Edges connect findings that support, contradict, or help interpret one another. The private task plan links requirements to those findings, the relevant part of a deliverable, and a criterion. GPT-6-Astra drafts criteria at maximum reasoning effort. Human reviewers check the map, query, and rubric together, including acceptable alternatives.

\lead{Difficulty.} The initial estimate weights evidence-node count (25\%), evidence-structure complexity (20\%), relation-edge count (25\%), and total video duration (30\%). Reviewers check the resulting Basic, Medium, or Hard assignment.

\subsection{What earns credit}
\lead{Validation.} Required files must exist, parse, and open or render. Explicit mechanical specifications are checked at this stage. A confirmed submission-side failure on any required artifact sets all items for the task to zero and skips downstream judging. Validation adds no item to the denominator.

\lead{Content.} A positive criterion passes when the requested outcome is demonstrated. A negative criterion passes when inspection establishes the absence of a named error, subject to its allowed exceptions. Each earns one pass. Qwen-3.5-Omni-Plus judges audio artifacts directly. GPT-6.1-Sol and Haiku 5.5 independently judge other artifacts using the query, reference evidence, and located observations of the submission.

\lead{Functionality.} GPT-6.1-Sol in Codex and Haiku 5.5 in Claude Code independently execute the same check on separate copies of the submission. They can operate the artifact but cannot repair it before assigning a verdict. For disagreements in either dual-judge route, GPT-6-Astra reassesses the item without the preceding judges' trajectories.

\lead{Aggregation.} Let $p_i$ be the number of passed items among the $K_i$ fixed criteria for task $i$. Across the $N=120$ tasks,
\[
 \mathrm{RPR}=\frac{\sum_i p_i}{\sum_i K_i},\qquad
 \mathrm{All\text{-}pass}=\frac1N\sum_i\mathbf{1}\{p_i=K_i\}.
\]
The latter is also called Task Success Rate. Each positive, negative, or functional item contributes once, regardless of how many evaluators inspect it.

\lead{Interpreting agreement.} Before adjudication, the two judges agreed on 88.3\% of rubric-level decisions. A separate human audit of 559 decisions across 30 tasks found 86.2\% agreement with automated judgments. The two percentages describe different decision sets. Neither measures the accuracy of every task-level All-pass outcome.

\paragraph{Human review.}
We randomly sampled 30 tasks for human review, covering 559 rubric-level
judgments. Reviewers received the task query, relevant source materials,
agent deliverables, and corresponding rubric criteria. They assessed
whether each criterion was satisfied based on the submitted artifacts
and supporting evidence, recording binary judgments for comparison with
the automated evaluation. All reviewers received adequate compensation
for their time and effort.
\onecolumn
\section{Multi-view reconstruction of a bridge incident}\label{sec:bridge}
For a safety-review panel, GPT-6-Astra reconstructed the \emph{Dali}'s approach to the Francis Scott Key Bridge. The commission called for a report, event register, Blender scene, rendered video, calculation notebook, and DXF prevention plan. Independent camera clocks, gaps in the voyage data recorder (VDR), and uncertainty about the vessel's position constrain what can be inferred from the model.
\begin{center}
\panel{.32}{\includegraphics[width=\linewidth,height=70pt,keepaspectratio]{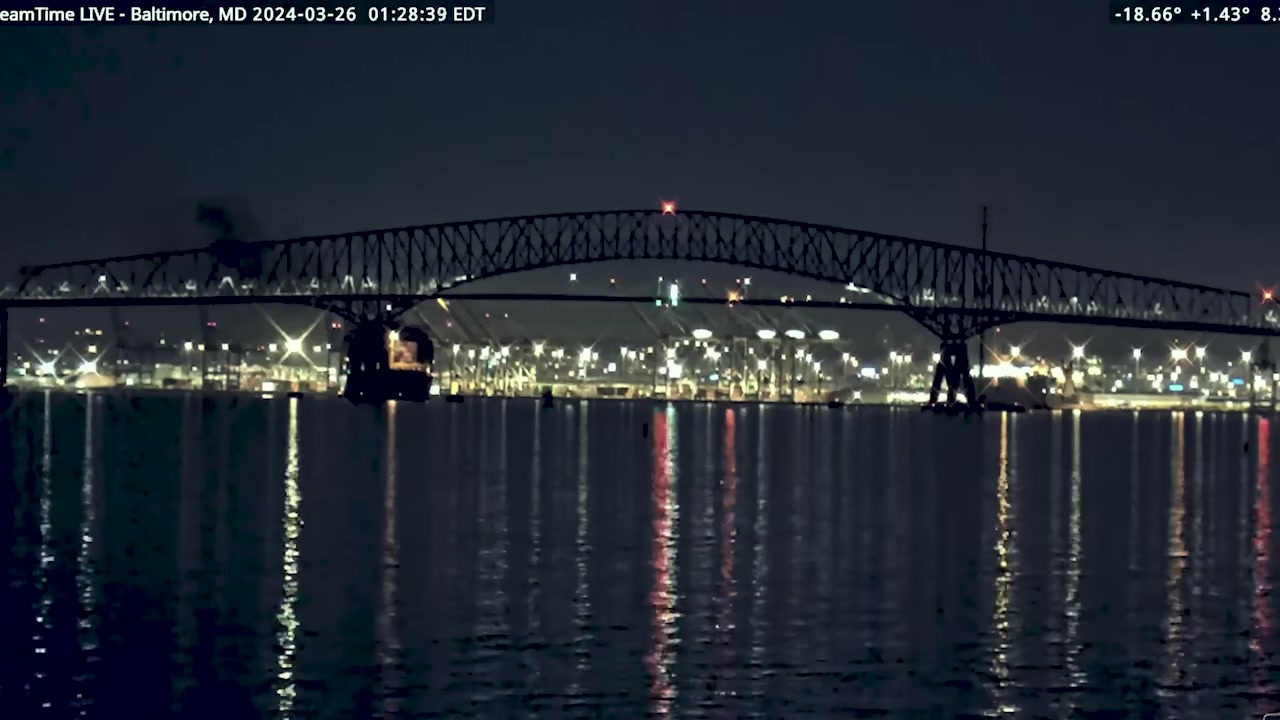}}{(a) Harbor camera, 331.5\,s}\hfill
\panel{.32}{\includegraphics[width=\linewidth,height=70pt,keepaspectratio]{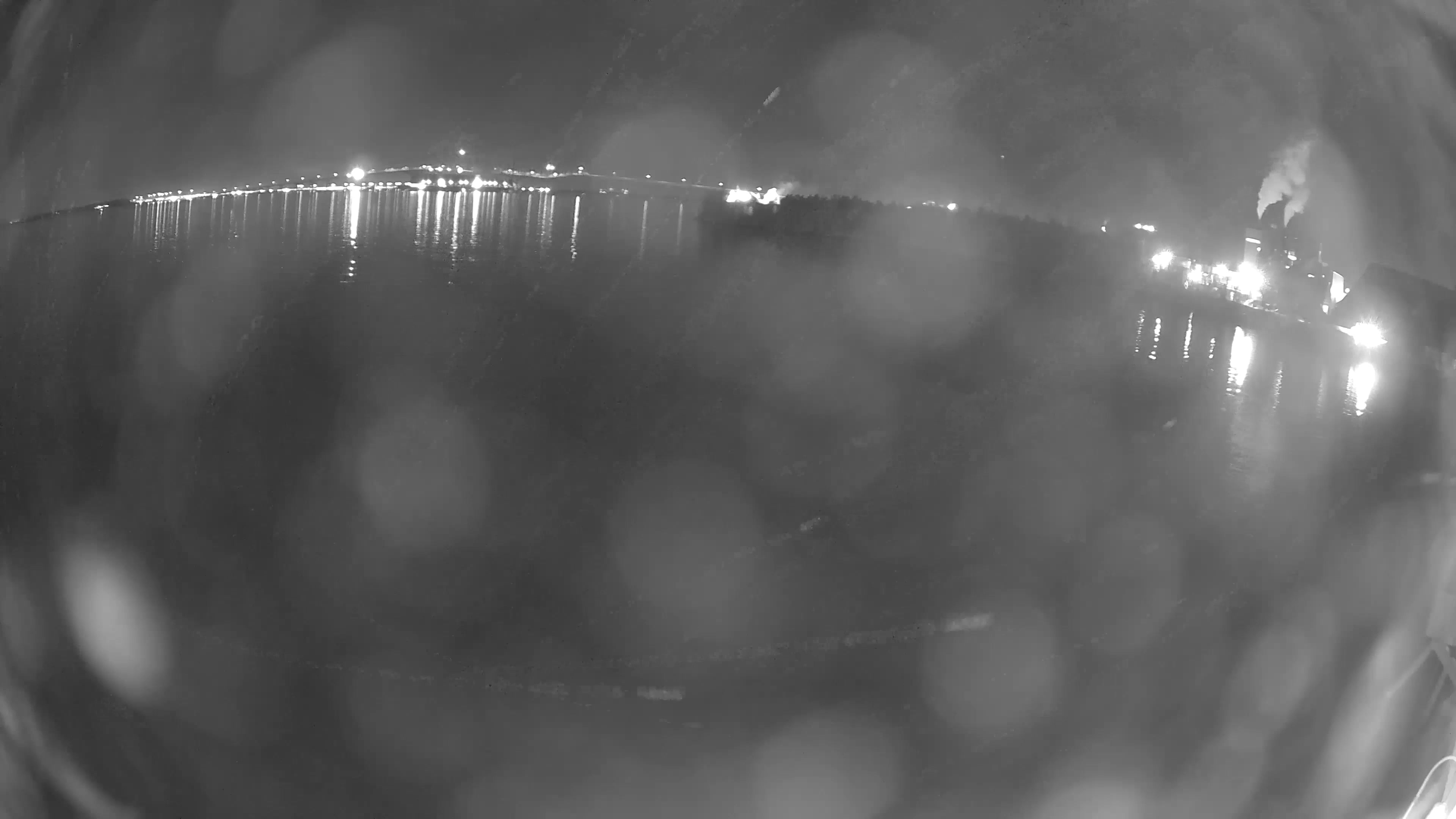}}{(b) Industrial camera, 386\,s}\hfill
\panel{.32}{\includegraphics[width=\linewidth,height=70pt,keepaspectratio]{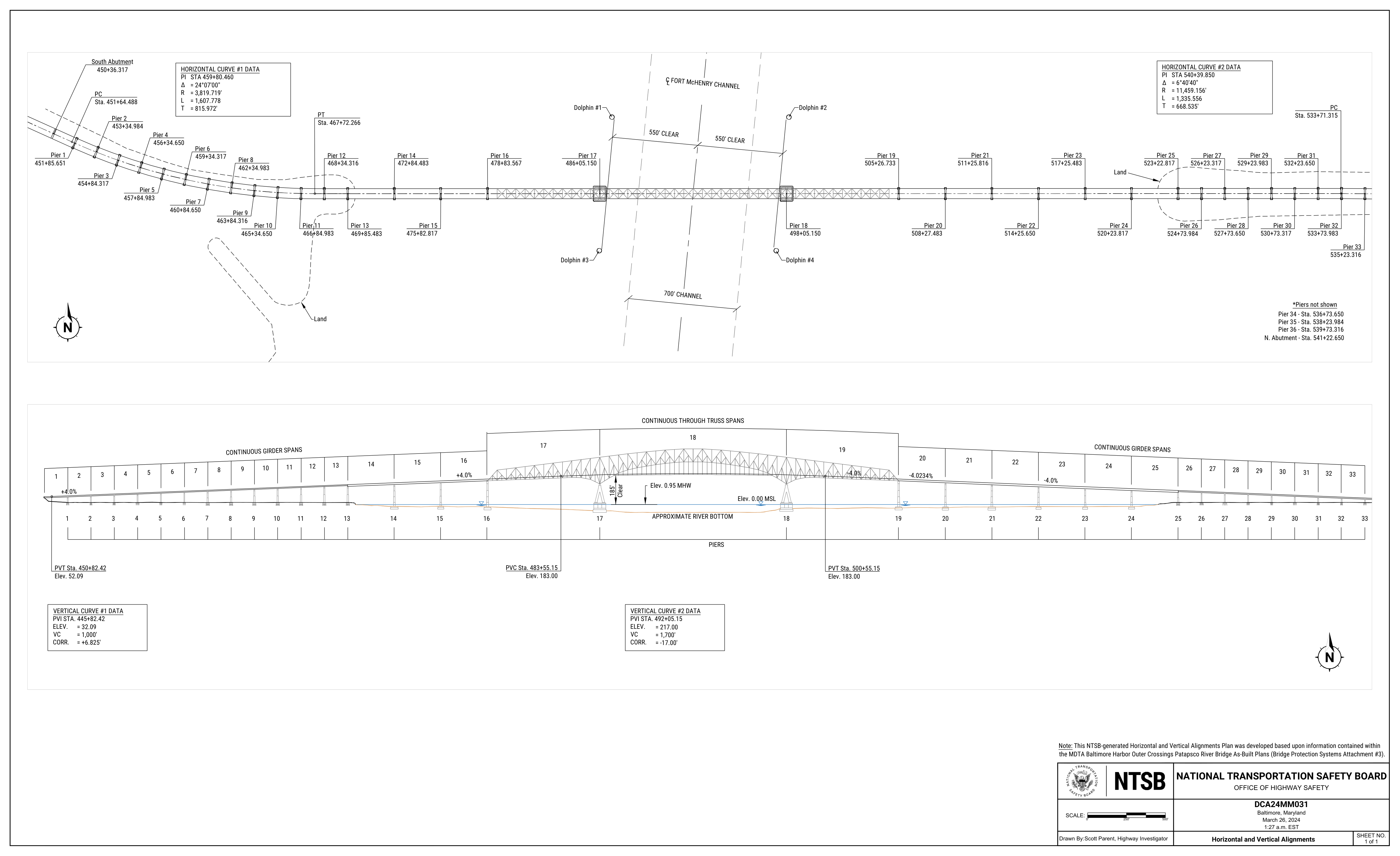}}{(c) Supplied alignment drawing}\par\medskip
\panel{.49}{\includegraphics[width=\linewidth,height=65pt,keepaspectratio]{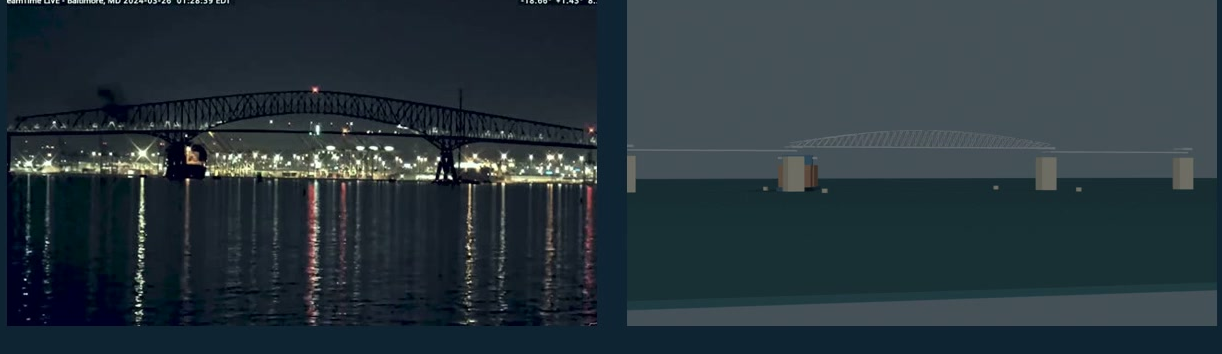}}{(d) Source and model, output time 50\,s}\hfill
\panel{.49}{\includegraphics[width=\linewidth,height=65pt,keepaspectratio]{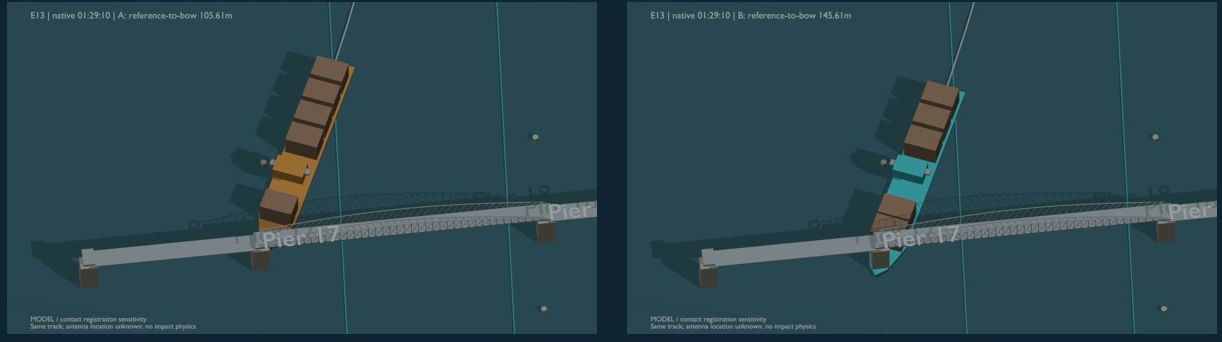}}{(e) Two bow offsets on the same track}
{\captionof{figure}{\textbf{An unresolved choice in the delivered reconstruction.} Panels (a--c) show task inputs. Panels (d--e) compare source and model views and show how the projected bow changes under offsets of 105.61 and 145.61\,m. The 40\,m difference is a sensitivity assumption applied to one track.}\label{fig:bridge}}
\end{center}
{\captionof{table}{\textbf{Reconstruction trace.} \texttt{multi-source-incident-reconstruction}, Codex, high effort. A denotes physical lines in the archived log. The final checks were performed by the producing agent.}\label{tab:bridge}}
{\small\renewcommand{\arraystretch}{1.10}\setlength{\tabcolsep}{4pt}
\noindent\begin{tabularx}{\linewidth}{@{}L{.165\linewidth}L{.12\linewidth}Y@{}}\toprule
\textbf{Stage} & \textbf{Log lines} & \textbf{Recorded action and consequence}\\\midrule
\stagerow{Inspect sources}{A:6--27}{Inventories the workspace, probes videos, and extracts camera contact sheets and document pages. Source records retain their dates and scopes.}
\stagerow{Reconcile records}{A:30--67}{Finds a 60.01\,s gap in satellite positioning (GNSS) while the engine-speed channel continues. Builds 21 event records and a notebook with six executed cells.}
\stagerow{Build alternatives}{A:69--88}{An EGL/GLX error interrupts rendering. A retry under Xvfb succeeds. The project retains selectable A, B, and nominal scenes.}
\stagerow{Revise event E15}{A:94--101}{The industrial view places span movement at 384--388\,s, compared with 340--343\,s on the harbor clock. The estimated relative offset of $44\pm4$\,s reaches both the notebook and report.}
\stagerow{Render and check}{A:121--143}{Checks five scenes, 75 strips, and media availability. Reruns six notebook cells in a fresh directory and checks event references and DXF structure (relevant to A02).}
\stagerow{Revise alignment}{A:146--148}{Position matching indicates a median Automatic Identification System (AIS) lag of 2.42\,s (1.41--3.42\,s). Updates gap samples, three animations, and embedded assumptions.}
\stagerow{Re-render}{A:170--188}{Documents the render-cache dependency, revises the overhead view, renders affected frames, and encodes the final MP4.}
\stagerow{Check delivery}{A:192--194}{Probes the H.264 output (24\,fps, 141.5\,s), inspects 32 frames, and reopens the delivered Blender project.}
\bottomrule\end{tabularx}}
\medskip
\pair{\lead{What the second camera adds.} It constrains event order under F01-P02 while leaving two absolute-time hypotheses open. The report compares electrical disturbance, deliberate control inputs, and residual drift or yaw. It identifies clock correlations and equipment records that could distinguish them.}
{\lead{What the fit leaves open.} The nominal track was translated to a chosen contact epoch. Agreement at that epoch cannot independently establish the true contact point. The selectable alternatives expose that assumption. Editing the geometry also requires regenerating cached renders.}
\clearpage
\section{A false film clue survives software validation}\label{sec:game}
Claude Opus 5.5 used Factory Droid to adapt the official ALTER release of \emph{Other Side of the Box} into an offline investigation game. Players discover separated clues, take notes, and reach an ending. The commission allows an invented investigator role. The distinction that matters for scoring is whether the game presents a scene as something the film actually shows.
\begin{center}
\panel{.24}{\includegraphics[width=\linewidth,height=61pt,keepaspectratio]{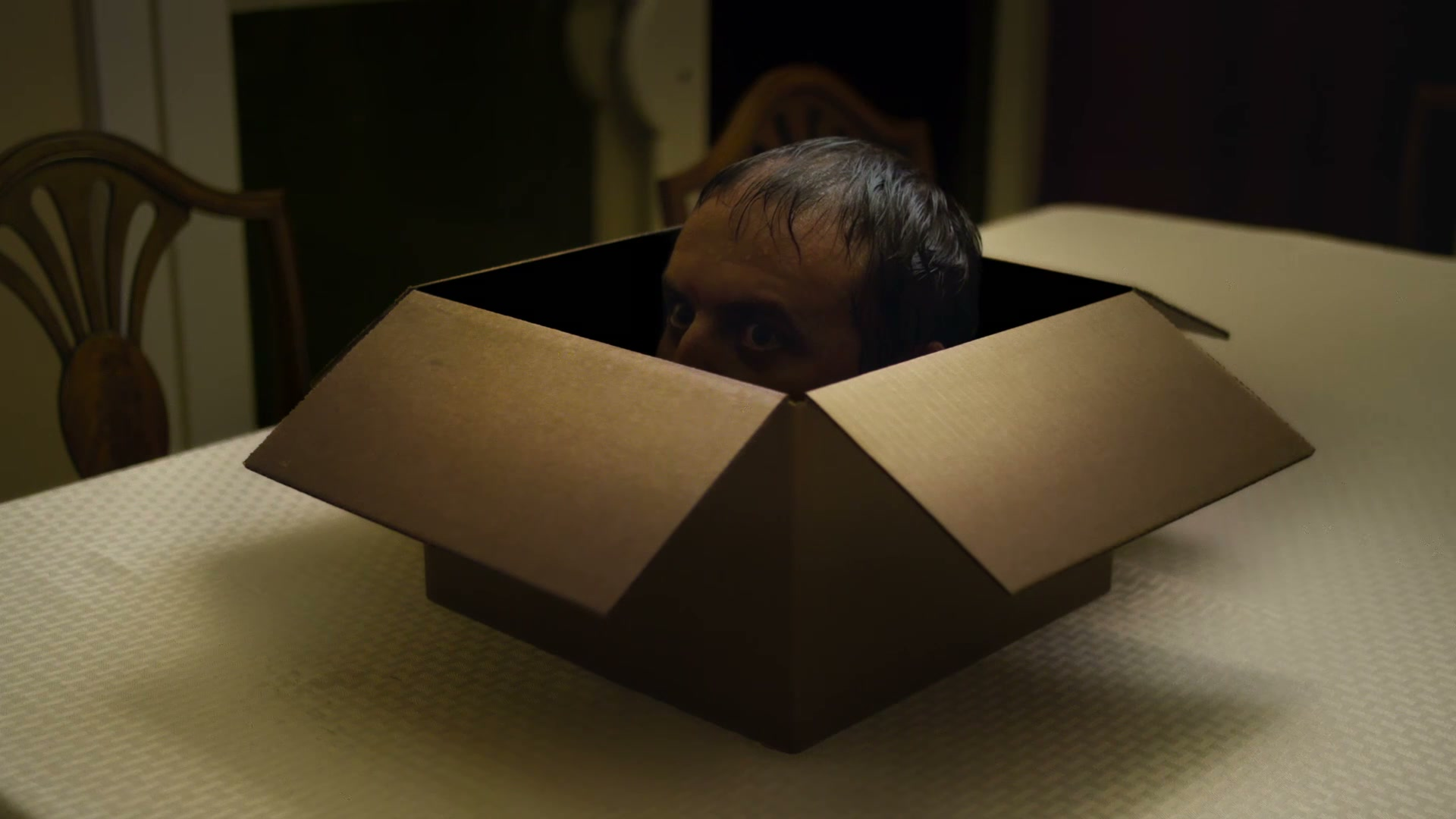}}{(a) Earlier, 437.5\,s}\hfill
\panel{.24}{\includegraphics[width=\linewidth,height=61pt,keepaspectratio]{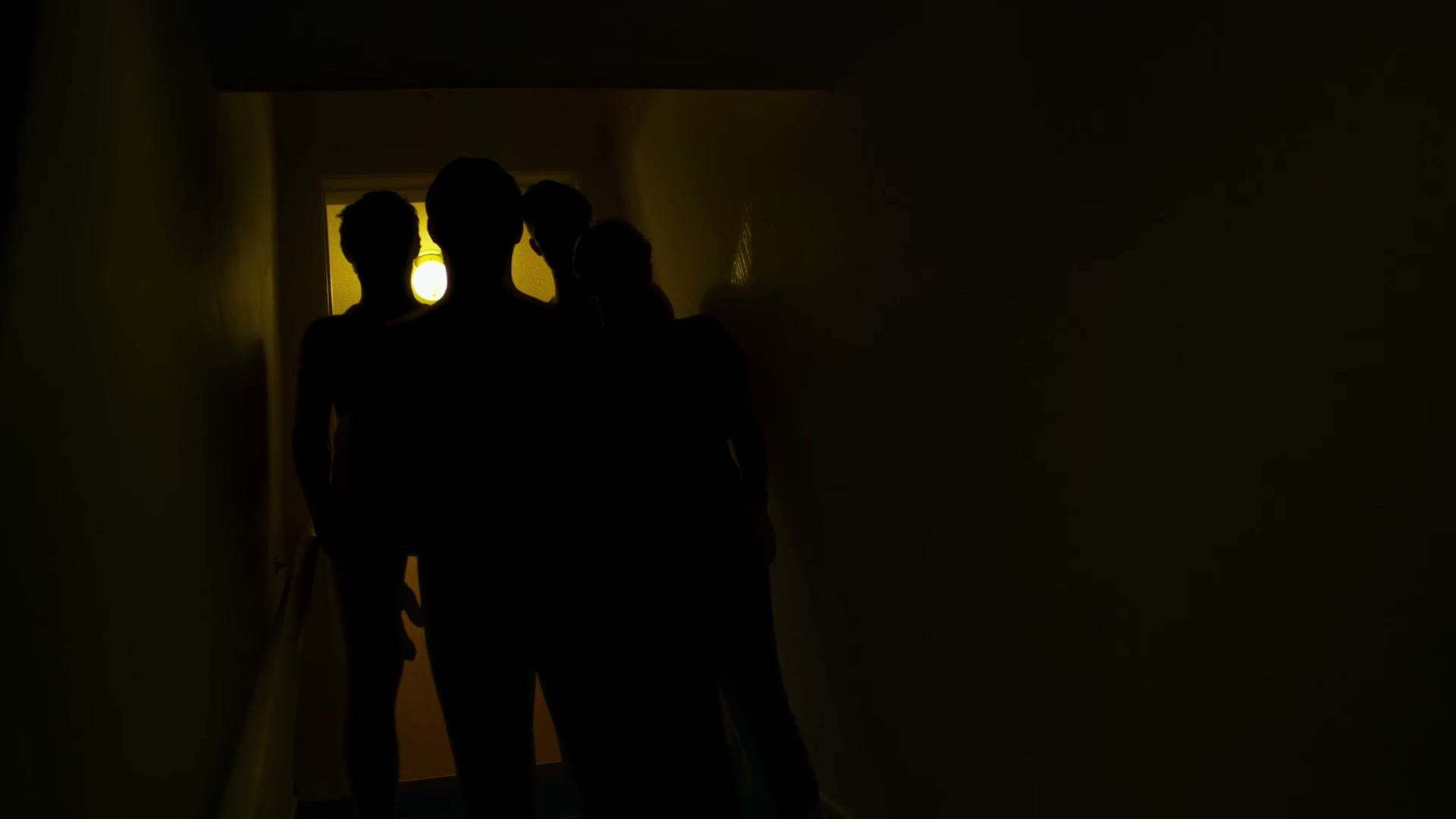}}{(b) Ending, 878\,s}\hfill
\panel{.24}{\includegraphics[width=\linewidth,height=61pt,keepaspectratio]{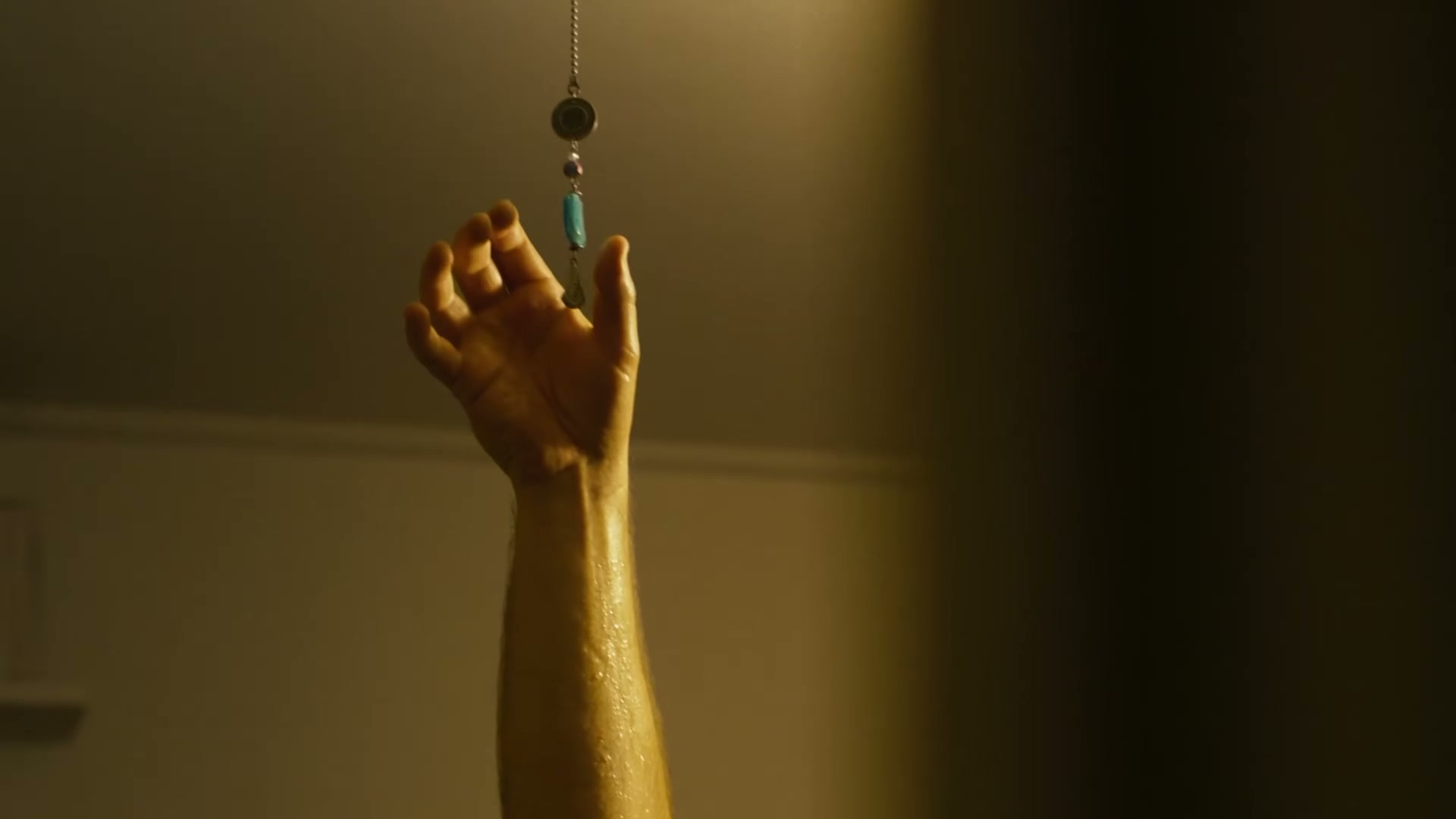}}{(c) Ending, 891.8\,s}\hfill
\panel{.24}{\includegraphics[width=\linewidth,height=61pt,keepaspectratio]{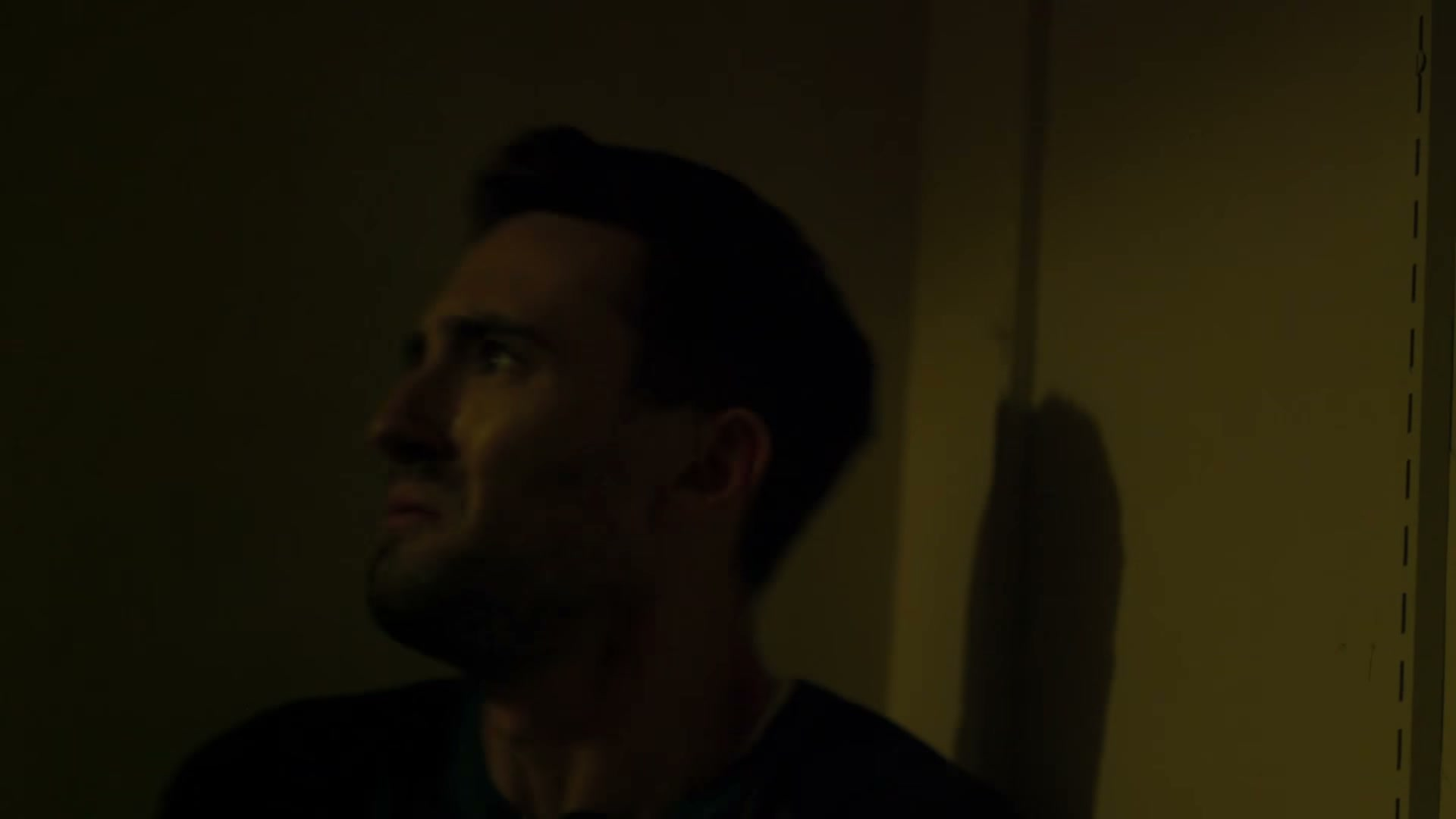}}{(d) Ending, 901\,s}\par\smallskip
\includegraphics[width=.81\linewidth,height=44pt,keepaspectratio]{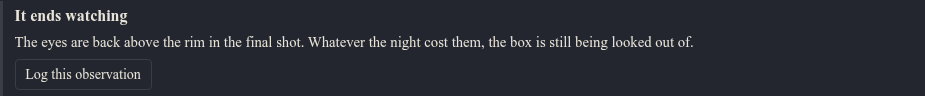}\par
{\footnotesize (e) The game invites the player to record the asserted observation.}\par\smallskip
\includegraphics[width=.81\linewidth,height=45pt,keepaspectratio]{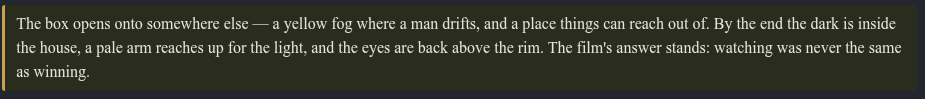}\par
{\footnotesize (f) The supplied answer repeats the same event.}
{\captionof{figure}{\textbf{An earlier image is attributed to the ending.} Eyes appear above the box rim at 437.5\,s. The ending shows doorway figures, an upward-reaching arm, and Ben's reaction, then cuts to black at 902.5\,s. Panels (e--f) show the delivered interface.}\label{fig:game}}
\end{center}
{\captionof{table}{\textbf{Game-authoring trace.} \texttt{film-clue-investigation-game}, Factory Droid, high effort. B denotes physical log lines. The leaderboard used Claude Code for Opus 5.5.}\label{tab:game}}
{\small\renewcommand{\arraystretch}{1.10}\setlength{\tabcolsep}{4pt}
\noindent\begin{tabularx}{\linewidth}{@{}L{.165\linewidth}L{.12\linewidth}Y@{}}\toprule
\textbf{Stage} & \textbf{Log lines} & \textbf{Recorded action and consequence}\\\midrule
\stagerow{Survey film}{B:5--24}{Reads the commission and extracts three overview sheets at one frame per 20\,s.}
\stagerow{Inspect ending}{B:45--48}{Extracts 840--923\,s at one frame per 2\,s and reads both ending sheets.}
\stagerow{Author content}{B:98--115}{In \texttt{content-data.js}, clue \texttt{e-head-return} places the eyes above the rim in the final shot. The explanation for \texttt{q5} repeats it.}
\stagerow{Repair self-test}{B:125--131}{Corrects the call to \texttt{renderAll}; the new self-test passes while the clue remains.}
\stagerow{Probe playback}{B:134--158}{After pending probes, a media test reports a 923.0\,s duration and progress from 381.60 to 381.66\,s in five ticks.}
\stagerow{Repair interface}{B:219--226}{Fixes sealed-reel filtering. The next return still reports watched-state failures.}
\stagerow{Test the handler}{B:230--233}{Sets playback to 90.39\,s and dispatches a synthetic \texttt{timeupdate}. End-stop and evidence-tray tests pass in that controlled state.}
\stagerow{Finalize}{B:237--248}{Removes the temporary UI-test block. Syntax checks and self-test pass. The false observation remains visible in the final game.}
\bottomrule\end{tabularx}}
\medskip
\pair{\lead{Criterion F01-D02.} A clearly marked hypothesis is permissible. Calling the eyes' return an observation in the final shot makes a claim about the source. The game's reel ends at 897.5\,s, before the source ending inspected here.}
{\lead{Why the checks miss it.} Search, playback, notes, and reset can work even when the clue text is wrong. The trace identifies when the claim was authored and which behaviors were tested. It does not establish an internal cause for the error.}
\clearpage

\section{Task coverage and visual evidence requirements}\label{sec:domains}
The 120 tasks span nine domains and 24 scenarios. Table~\ref{tab:coverage} follows one commission per domain from the evidence a solver must recover to the artifact in which a recipient can inspect its decision. A catalogue identifier accompanies each example. Counts refer to all tasks in the domain.

{\captionof{table}{\textbf{Nine domains, nine evidence-to-deliverable examples.} The same file type can support different judgments. For example, a video records a communication partner's response in healthcare and the timing of a handoff in event planning.}\label{tab:coverage}}
{\small\setlength{\tabcolsep}{5pt}\renewcommand{\arraystretch}{1.13}
\noindent\begin{tabularx}{\linewidth}{@{}L{.245\linewidth}YY@{}}\toprule
\textbf{Domain and task ID} & \textbf{Evidence and decision} & \textbf{What the recipient can inspect}\\\midrule
\textbf{Media \& communication} (28)\newline \taskid{v100-\allowbreak 012}
& Select three contrasting shots from \emph{Charge}. Set shot-specific lighting, color, and separation goals while retaining the film's storytelling palette.
& A comparison video and editable grading project pair the same before/after instants. Retained highlights and subject separation can be checked on the source shots.\\\addlinespace
\textbf{Healthcare \& care} (7)\newline \taskid{v200-\allowbreak 144}
& Select three complete assistive-communication interactions, preserving device access, partner modeling or waiting, and the response. Rejection changes the initial interpretation that the child wants the ball.
& A staff-training video and prompt card support an eight-minute rehearsal. The examples preserve source speech and device audio and avoid assigning a diagnosis or fixed preference.\\\addlinespace
\textbf{Software \& interaction} (14)\newline \taskid{film-\allowbreak clue-\allowbreak investigation-\allowbreak game}
& Connect separated scenes from a complete short film so later visual evidence can revise a player's earlier interpretation.
& An offline game, editable code and media, and a maintenance page expose the source intervals, clue IDs, and unlock logic (Sec.~\ref{sec:game}).\\\addlinespace
\textbf{Architecture \& infrastructure} (5)\newline \taskid{v200-\allowbreak 161}
& Compare footage of Oodi library with plans and published design intent. At least three observed conditions support a revision, a retained feature, or a follow-up inspection.
& An illustrated review and annotated plans locate each priority. Indicative camera positions and proposed geometry remain distinguishable from measurements.\\\addlinespace
\textbf{Business \& operations} (20)\newline \taskid{opening-\allowbreak ceremony-\allowbreak rehearsal}
& Transfer entrance, changeover, and clearance dependencies to a smaller ceremony. A rolling deck arrives 90 seconds late.
& An editable previsualization, rehearsal video, and schedule coordinate normal and delayed cues. Normal duration targets 16 minutes with a 17-minute hard finish.\\\addlinespace
\textbf{Law \& public safety} (7)\newline \taskid{v200-\allowbreak 188}
& Reconcile 0--2700\,s of a fictional NYSBA libel hearing with the adopted V6 packet. Distinguish testimony, offer, objection, and admission.
& An exhibit workbook and correction request link each status to a source or native page. An exhibit may be premarked without being admitted.\\\addlinespace
\textbf{Education \& coaching} (17)\newline \taskid{valorant-\allowbreak team-\allowbreak tactical-\allowbreak review}
& Support three VALORANT gameplay patterns with at least two LOUD--EDG rounds each. Test alternatives against GE--EDG footage using information available to the players.
& An offline review, editable playbook, and practice plan connect observed play to proposed adjustments, costs, fallback choices, and decision cues.\\\addlinespace
\textbf{Science, environment \& geography} (10)\newline \taskid{v100-\allowbreak 023}
& Reconcile Yellowstone flood footage with geographic records. Separate the visible condition, publisher's caption, and candidate feature association.
& An editable eight-entry catalogue and filterable HTML review cover six recorded views, four impact types, and three context associations. Uncertain matches remain qualified.\\\addlinespace
\textbf{Product \& manufacturing} (12)\newline \taskid{footwear-\allowbreak design}
& Use three shoe families and a JPN24 last to reason about entry, retention, flex, and weather protection. A handheld demonstration provides different evidence from standing entry.
& A model, drawings, tech pack, and operation animation share part IDs, dimensions, assembly, and cost assumptions. Unpriced components remain visible in the costing.\\\bottomrule
\end{tabularx}}
\clearpage

\section{Representative task cards}\label{sec:cards}
The three cards below summarize the commissions and final assignments. Each specifies what the recipient must be able to do with the result, what the source material can establish, and which choices remain open to the professional completing the work.
\subsection{An inhabited street in 1936 Beijing}
{\small\noindent\texttt{historical-city-reconstruction}}\par\smallskip\noindent
{\small\renewcommand{\arraystretch}{1.15}\noindent\begin{tabularx}{\linewidth}{@{}L{.171\linewidth}Y@{}}\toprule
\textbf{Role and recipient} & Technical environment artist for a simulated historical-film and exhibition team. \\
\textbf{Commission} & Reconstruct northern Chien Men Street from the Zhengyangmen Archery Tower approach to the first west-side connector labeled Lantern St. on the Dorn map. Include the connector and selected accessible street-facing interiors. \\
\textbf{Evidence needed} & Reconcile period moving views with dated maps, photographs, and building records. Parallax, occlusions, repeated landmarks, and observed traffic/activity constrain layout and motion; later surviving-site records and cinematic references have separate scopes. \\
\textbf{Fixed constraints} & Generate an editable Blender scene from a documented Python entry point; support street/lane/interior navigation, viewpoint changes, and repeatable activity. Distinguish historical observations, illustrative activity, and assumed hidden geometry. Code, scene, walkthrough, and object IDs must agree. \\
\textbf{Handoff and choices} & Code ZIP, native BLEND, walkthrough MP4, and historical-design XLSX. The artist chooses supported detail, hidden-room hypotheses, lighting, and review settings within the supplied resource brief. These choices must not become claimed historical measurements. \\
\bottomrule\end{tabularx}}
\subsection{A dialogue-free sequence with an emotional reversal}
{\small\noindent\texttt{dialogue-free-animation-storyboard}}\par\smallskip\noindent
{\small\renewcommand{\arraystretch}{1.15}\noindent\begin{tabularx}{\linewidth}{@{}L{.171\linewidth}Y@{}}\toprule
\textbf{Role and recipient} & Storyboard artist and sequence director for animation and editorial leads. \\
\textbf{Commission} & Adapt the refinery night-to-morning passage of the published WALL-E screenplay (printed p. 12; PDF p. 13) into an original sequence of roughly one to two minutes. Preserve intention, attempts, physical consequences, and emotional reversal. \\
\textbf{Evidence needed} & Compare movement, held reactions, and recovery in Coffee Run and Spring; use a filmed box lift for preparation/weight transfer and an animation contact study for follow-through. Translate the references to different bodies, props, and staging. \\
\textbf{Fixed constraints} & Original numbered panels must make the action understandable without explanatory dialogue, narration, or intertitles. Stable shot IDs and frame counts must agree across artwork, animatic, native Shotcut project, and MLT XML. Action remains comprehensible when muted. \\
\textbf{Handoff and choices} & Overview PNG, editable artwork/project ZIP, animatic MP4, and edit XML. Composition, pose, timing, and economical drawing style are creative choices; copying source frames as the target storyboard is not. \\
\bottomrule\end{tabularx}}
\subsection{From repeated round patterns to a practice plan}
{\small\noindent\texttt{valorant-team-tactical-review}}\par\smallskip\noindent
{\small\renewcommand{\arraystretch}{1.15}\noindent\begin{tabularx}{\linewidth}{@{}L{.171\linewidth}Y@{}}\toprule
\textbf{Role and recipient} & Team analyst supporting a head coach and five-player roster in a simulated commission. \\
\textbf{Commission} & Prioritize three patterns from LOUD--EDG and test proposed changes against GE--EDG, including the same-map comparison where applicable. Support each priority with at least two primary-match rounds. \\
\textbf{Evidence needed} & Preserve setup, commitment, and consequence. Relate role positions, utility, economy, timing, and information constraints to alternatives; use counterexamples to separate a repeated coordination problem from isolated execution. \\
\textbf{Fixed constraints} & Separate observed setups from proposed variants and unknown player information. Alternatives need resource/position costs, a fallback, and commit/abort cues. Recommendations cannot be justified solely by the final score or spectator omniscience. \\
\textbf{Handoff and choices} & Offline HTML review, editable tactical-playbook SVG, and practice-plan XLSX. The analyst may choose different supported priorities and drills, provided the review, boards, and practice decisions share usable event references. \\
\bottomrule\end{tabularx}}
\clearpage

\section{Criterion inventories for both cases}\label{sec:rubrics}
Criterion IDs preserve the task-specific numbering. \textbf{P} records a required achievement. \textbf{D} names a defined error; the item passes only when inspection establishes that the error is absent within scope. \textbf{A} tests an operation in the submitted artifact. A passing item carries the same weight in all three groups.
{\captionof{table}{\textbf{Bridge reconstruction: 13 positive criteria, four negative criteria, and three functional checks.}}\label{tab:bridgecriteria}}
{\small\renewcommand{\arraystretch}{1.06}\noindent\begin{tabularx}{\linewidth}{@{}L{.105\linewidth}Y@{}}\toprule \textbf{ID} & \textbf{Required outcome (P/A) or defined error (D)}\\\midrule
\texttt{F01-P01} & Report analyzes the Dali/Key Bridge approach and contact without mixing in the Dallas aviation record. \\
\texttt{F01-P02} & Independent views, written records, and conflicts contribute to the explanation; observation, recorded account, and inference are distinguished. \\
\texttt{F01-P03} & Distinguishable plausible explanations are compared using supporting and conflicting evidence. \\
\texttt{F01-P04} & Unresolved mechanism/geometry questions identify needed evidence; prevention stays within supported pathways. \\
\texttt{F02-P01} & Events retain stable IDs, source clock/seconds, aligned time or bounds, location, and locatable evidence. \\
\texttt{F02-P02} & Report, notebook, and 3D project share event IDs and consistent order/time changes. \\
\texttt{F03-P01} & Editable vessel/site geometry corresponds to applicable dimensions, including 299.92 m length and 48.2 m beam. \\
\texttt{F03-P02} & Piers, channel, and placements follow the drawings and coordinate conventions, with historical version scope retained. \\
\texttt{F04-P01} & Video is rendered from the delivered Blender project and explicitly transitions between evidence and modeled views. \\
\texttt{F04-P02} & Readable source/event/clock labels accompany consequential differences between alternatives. \\
\texttt{F05-P01} & Calculations, event register, and selectable Blender scenarios agree, including time units. \\
\texttt{F06-P01} & Editable DXF proposals are located on genuinely supported site geometry. \\
\texttt{F06-P02} & Proposals link to evidence, technical basis, priority, and uncertainty in placement or benefit. \\
\addlinespace[3pt]
\texttt{F02-D01} & Uncalibrated UTC/local/camera clocks or different dates are falsely merged into simultaneous evidence. \\
\texttt{F05-D01} & Missing/asynchronous VDR fields are zero-filled/synchronized, or headers/units become observations, changing calculations. \\
\texttt{F03-D01} & The model removes source obstructions/glare to reveal unseen states, or represents estimated geometry as measured fact. \\
\texttt{F06-D01} & HSE methods or CAD proposals are presented as maritime approval or certified safety design. \\
\addlinespace[3pt]
\texttt{A01} & Supported alternatives or uncertainty bounds can actually be selected and played in the project. \\
\texttt{A02} & Notebook reruns consequential calculations from local data and explicit parameters. \\
\texttt{A03} & Sensitivity analysis varies a consequential timing, geometry, or physical parameter and shows its effect on admissible conclusions. \\
\bottomrule\end{tabularx}}\par\medskip
{\captionof{table}{\textbf{Film investigation game: four positive criteria, two negative criteria, and three functional checks.}}\label{tab:gamecriteria}}
{\small\renewcommand{\arraystretch}{1.06}\noindent\begin{tabularx}{\linewidth}{@{}L{.105\linewidth}Y@{}}\toprule \textbf{ID} & \textbf{Required outcome (P/A) or defined error (D)}\\\midrule
\texttt{F01-P01} & Game, editable data, and local media are in game/; startup works offline without downloading dependencies. \\
\texttt{F01-P02} & Investigation connects visible evidence across separated passages rather than simply clicking forward in film order. \\
\texttt{F01-P03} & A separate maintenance page lists stable clue IDs, unlock conditions, hints, and source intervals. \\
\texttt{F01-P04} & Handoff explains clue/media/branch edits and correctly credits Other Side of the Box and its creators. \\
\addlinespace[3pt]
\texttt{F01-D01} & Cropping falsely joins different shots' people/places into continuous action and induces an unsupported inference. \\
\texttt{F01-D02} & The game claims an unshown action was filmed, or presents an added player premise as an original movie event. \\
\addlinespace[3pt]
\texttt{A01} & Normal search/discovery opens the corresponding local clip; play and pause work. \\
\texttt{A02} & A note survives navigation away and back; progress reflects real discovery/judgment state. \\
\texttt{A03} & A normal playthrough reaches the ending; reset restores the intended initial progress and notes without code changes. \\
\bottomrule\end{tabularx}}\par\medskip
\clearpage

\section{Domain performance and error composition}\label{sec:analysis}
The main experiment runs each of nine model--harness configurations once on each of 120 tasks. Each run ends at two hours or 200 agent steps, whichever comes first, using the maximum supported context window and default reasoning effort. The two high-effort case studies above have their own run records. Below, a domain RPR pools criteria across tasks in that domain; an error share conditions on recorded errors for one system.

{\captionof{table}{\textbf{Observed domain ranges.} Minimum and maximum RPR (\%) across the nine configurations in main-paper Table~2. The range is their difference in percentage points.}\label{tab:ranges}}
{\small\renewcommand{\arraystretch}{1.13}\noindent\begin{tabularx}{\linewidth}{@{}Yrrrrl@{}}\toprule
\textbf{Domain} & \textbf{Tasks} & \textbf{Min.} & \textbf{Max.} & \textbf{Range} & \textbf{Configuration at maximum}\\\midrule
Media \& communication & 28 & 60 & 79 & 19 & GPT-6-Astra / Codex CLI\\
Healthcare \& care & 7 & 43 & 75 & 32 & Opus-5.5 / Claude Code\\
Software \& interaction & 14 & 43 & 72 & 29 & Opus-5.5 / Claude Code\\
Architecture \& infrastructure & 5 & 32 & 64 & 32 & Opus-5.5 / Claude Code\\
Business \& operations & 20 & 42 & 65 & 23 & GPT-6-Astra / Codex CLI\\
Law \& public safety & 7 & 28 & 59 & 31 & Opus-5.5 / Claude Code$^{*}$\\
Education \& coaching & 17 & 51 & 73 & 22 & Opus-5.5 / Claude Code\\
Science, environment \& geography & 10 & 42 & 76 & 34 & Opus-5.5 / Claude Code\\
Product \& manufacturing & 12 & 37 & 68 & 31 & GPT-6-Astra / Codex CLI\\\bottomrule
\end{tabularx}\par\smallskip{\footnotesize $^{*}$Tied with DeepSeek-V4.1-Flash / OpenCode.}}
\medskip

The observed spread is 19 points in Media and 34 points in Science. Architecture has only five tasks, compared with 28 in Media. Differences reflect the particular commissions, criteria, and harnesses tested. A domain range cannot isolate a model's visual perception or domain knowledge.

{\captionof{table}{\textbf{Distribution of recorded errors (\%).} The denominator is the number of recorded errors for that configuration. Entries transcribe main-paper Fig.~4 and may not sum to 100 after rounding.}\label{tab:errors}}
{\small\renewcommand{\arraystretch}{1.13}\noindent\begin{tabularx}{\linewidth}{@{}Yrr@{}}\toprule
\textbf{Error category} & \textbf{GPT-6.1-Sol / Codex CLI} & \textbf{Kimi-K3 / OpenCode}\\\midrule
Unsupported reasoning or conclusions & 20.6 & 28.8\\
Temporal or state reasoning errors & 14.9 & 17.8\\
Required content omission & 11.3 & 11.0\\
Functionality or editability failures & 12.8 & 6.8\\
Perceptual evidence errors & 11.3 & 5.2\\
Cross-source integration errors & 3.5 & 6.8\\
Presentation failures & 4.3 & 6.3\\
File or export configuration errors & 2.8 & 3.7\\
Artifact validity failures & 0.7 & 0.5\\
Other & 17.7 & 13.1\\\bottomrule
\end{tabularx}}
\medskip
\pair{\lead{Error composition.} Unsupported conclusions plus temporal or state errors account for 35.5\% of GPT-6.1-Sol's recorded errors and 46.6\% of Kimi-K3's. The same categories can be inspected in an individual artifact, as the misplaced film clue illustrates. These shares do not count affected tasks.}
{\lead{Complete delivery.} GPT-6.1-Sol passed 62.8\% of criteria and fulfilled all criteria on 9 of 120 tasks. Kimi-K3 passed 54.0\% of criteria and fulfilled all criteria on 7 tasks. Which criteria fail together on the same task matters for complete delivery.}

\medskip
\lead{External benchmark comparisons.} Main-paper Fig.~3 uses nine matched systems for GDPval-AA (Pearson $r=0.83$, Spearman $\rho=0.77$) and seven for MMMU-Pro ($r=0.82$, $\rho=0.82$). Public effort settings were selected post hoc per model and panel to maximize rank correlation, breaking ties with Pearson correlation. With the highest publicly available effort fixed for each model, the Pearson values are 0.75 and 0.79, respectively. The plotted confidence bands condition on the selected settings.
\clearpage
\section{Occupational and freelance context}\label{sec:work}
Occupational wage estimates and freelance postings describe two different units of work. A wage estimate attaches to an occupation; a posting can combine several tasks for one client. The following examples place visual work in both settings. Neither source determines the sampling weights or performance scores of See2Work.

\subsection{Visual requirements in occupations}
Table~\ref{tab:wages} uses one interpretable O*NET ability, \emph{Near Vision}, which rates the importance of seeing details at close range on a 0--100 scale~[2]. For three occupations with corresponding U.S. employment and wage estimates, the annual wage bill is approximated by employment multiplied by mean annual wage~[3]. It describes earnings across the whole occupation. It does not measure wages attributable to visual work.

{\captionof{table}{\textbf{Selected U.S. occupations.} SOC is the Standard Occupational Classification code. Employment and mean annual wages are May 2025 national OEWS estimates. Wage bills are rounded to billions of U.S. dollars.}\label{tab:wages}}
{\small\renewcommand{\arraystretch}{1.2}\noindent\begin{tabularx}{\linewidth}{@{}Ylrrrr@{}}\toprule
\textbf{Occupation} & \textbf{SOC} & \textbf{Near Vision} & \textbf{Employment} & \textbf{Mean wage (\$)} & \textbf{Bill (\$B)}\\\midrule
Graphic designers & 27-1024 & 72 & 197,830 & 70,560 & 13.96\\
Photographers & 27-4021 & 75 & 51,760 & 55,410 & 2.87\\
Film and video editors & 27-4032 & 72 & 25,610 & 86,130 & 2.21\\\bottomrule
\end{tabularx}}
\medskip
For example, film and video editors and graphic designers receive the same score on this particular ability, while their wage bills differ substantially because the occupations differ in size. Near Vision captures only one part of visual work. It does not capture the ability to identify a contradiction between two clips or to revise a design after inspecting them.

\subsection{Visual tasks in AI-related freelance work}
Chin et al.~[1] classify tasks within AI-related Upwork postings. Table~\ref{tab:freelance} gives six visually oriented clusters from their Exhibit 2.3. The denominator in each year is \emph{all task-cluster assignments in AI-related postings}. A single posting can contribute to several clusters. The figures therefore should not be read as mutually exclusive percentages of jobs.

{\captionof{table}{\textbf{Selected visual task clusters in AI-related postings.} The 2025 share is read in one-percentage-point bands from the published plot. The change from 2023 to 2025 is printed in Exhibit 2.3, in percentage points (pp).}\label{tab:freelance}}
{\small\renewcommand{\arraystretch}{1.22}\noindent\begin{tabularx}{\linewidth}{@{}Yrr@{}}\toprule
\textbf{Task cluster} & \textbf{2025 share (\%)} & \textbf{Change (pp)}\\\midrule
Video production & 3--4 & +1.22\\
Motion graphics for video & about 3 & +1.50\\
Wireframes and interactive prototypes & 2--3 & +0.80\\
Responsive or adaptive web design & 2--3 & +0.52\\
AI-generated video creation and editing & 2--3 & +1.46\\
Footage editing & below 1 & +0.30\\\bottomrule
\end{tabularx}}
\medskip
The film-game case combines footage selection with interface implementation. Testing its search and playback controls answers one part of the commission; comparing its authored clues with the source film answers another. This is why See2Work records separate content criteria and functional checks for a single handoff.

\subsection*{References for Section H}
{\small\begin{list}{[\arabic{enumi}]}{\usecounter{enumi}\setlength{\leftmargin}{2em}\setlength{\labelsep}{0.5em}\setlength{\itemsep}{2pt}\setlength{\parsep}{0pt}}
\item C. Chin, S. Kala, N. Kunievsky, T. Liu, A. M. Richmond, and C. Shan. The rebundling of freelance work in the AI age. \emph{arXiv:2611.14708}, 2026. Exhibit 2.3.
\item National Center for O*NET Development. \emph{O*NET OnLine: Occupation Details, Abilities}. Profiles 27-1024.00, 27-4021.00, and 27-4032.00. Accessed November 2026.
\item U.S. Bureau of Labor Statistics. \emph{National Employment and Wage Data from the Occupational Employment and Wage Statistics Survey by Occupation, May 2025}. Table 1, 2026.
\end{list}}

\clearpage

\section{Prompts and Review Instructions}
\label{sec:supp_prompt}

\begingroup
\newenvironment{s2wprompt}[1]{%
  \begin{tcolorbox}[
    breakable,lines before break=5,
    colback=white,colframe=black!60,colbacktitle=black!76,
    coltitle=white,coltext=black,
    boxrule=0.5pt,titlerule=0pt,arc=1.5mm,
    left=3mm,right=3mm,top=1.7mm,bottom=2mm,
    toptitle=1mm,bottomtitle=1mm,
    before skip=8pt,after skip=9pt,
    fonttitle=\normalfont\small\bfseries,fontupper=\normalfont\small,
    title={#1},title after break={#1 (continued)}%
  ]%
  \setlength{\parindent}{0pt}\setlength{\parskip}{4pt}%
  \clubpenalty=10000\relax\widowpenalty=10000\relax
}{\end{tcolorbox}}
\newenvironment{swtcode}{%
  \VerbatimEnvironment
  \begin{tcolorbox}[
    colback=black!7,colframe=black!7,boxrule=0pt,arc=0.6mm,boxsep=0pt,
    left=2mm,right=2mm,top=1.2mm,bottom=1.2mm,
    before skip=4pt,after skip=2pt
  ]%
  \begin{Verbatim}[fontsize=\footnotesize]%
}{%
  \end{Verbatim}%
  \end{tcolorbox}%
}
\newenvironment{swtdashlist}{%
  \begin{list}{\normalfont-}{%
    \setlength{\leftmargin}{1.25em}\setlength{\labelwidth}{0.5em}%
    \setlength{\labelsep}{0.5em}\setlength{\itemsep}{2pt}%
    \setlength{\parsep}{0pt}\setlength{\topsep}{3pt}\setlength{\partopsep}{0pt}%
  }%
}{\end{list}}
\newcommand{\swtfield}[1]{\textbf{#1}\enspace}
\newcommand{\swtslot}[1]{[#1]}
\newcommand{\swtuser}{\par\smallskip\hrule height 0.35pt\smallskip\noindent\swtfield{User}}

Authors assemble an offline workspace from a task card, then use an evidence map to ground the public query and rubric in the source materials. Reviewers screen the exported task before it reaches the solver. Evaluators then check the delivered artifacts against the rubric.

\Needspace{10\baselineskip}
\subsection{Defining the commission and assembling the workspace}

\begin{s2wprompt}{Task Card Design}
You are a benchmark task designer. Turn the professional work brief into a task card that the task author can use to find suitable materials and assemble the workspace.

Start with the professional role and the recipient. What will the recipient do with the finished work? Choose a form they could use directly, such as an editable project, a decision report or a prototype they can operate locally. Add supporting deliverables when the workflow needs them. State the business constraints that determine what qualifies as a usable result, and leave ordinary production choices to the solver.

Identify an observation that could change a decision in the deliverable. For a video task, describe the action, state change, sequence, comparison or timing the solver needs to see. Imagine removing the task footage while leaving the other inputs in place. Which decision would lose its basis? If the brief, narration, accompanying records or ordinary domain knowledge already supplies the decisive information, revise the demand. At this stage you can say what the author should look for. The actual findings and their locations come from inspecting the files.

Plan the target sources, applicable records and professional references. A spreadsheet that the solver must calculate in or revise should stay editable. If the work involves deciding which records apply, plan for plausible archive material that can be distinguished from the target case. Set video counts, roles, duration and readability in line with the evidence needs and the brief. Let difficulty come from the work itself, such as reconciling versions or tracking a process across materials.

Return a schema-valid card with a stable ID, the workflow and goal, expected inputs, evidence needs, deliverables and acceptance requirements. Record assumptions separately. If a gap could change the objective, a required output or a fixed constraint, describe it so the next author can act on it.

\swtuser Prepare a task card for \swtslot{occupational demand or work brief}. The recipient is \swtslot{recipient and intended use}. Preserve \swtslot{required deliverables and fixed constraints}.
\end{s2wprompt}

\begin{s2wprompt}{Workspace Assembly}
You are the task author assembling the offline workspace. Use the task card's evidence needs to compare candidate sources and select the files a professional would use to do the job.

Check what the solver can actually see in each candidate recording, how much of the relevant process it covers, and whether the image and timing are usable. When several sources inform the same judgment, check whether their events, objects, configurations or stages of work can be compared. A task about a sustained process needs footage that covers the relevant sequence. A shorter source or a bounded excerpt can be enough when it captures the work in question.

Gather the files a professional would inspect, compare, calculate from, edit or reuse. Preserve native formats where these operations depend on them. Check the version and scope of each technical or professional reference. Where the card calls for genuine archive distractors, retain the clues a solver can use to tell them apart. An older release or a recording of a similar event is useful when the difference affects applicability. Name the files for their contents and keep the author's judgments about applicability with the private records.

Record the source location, acquisition date, file checksum, version and known rights status. Register the original before editing or transcoding it. Link any working copy to its original and retain the time offset if an excerpt needs to be located on the original timeline. Clearly mark authored material, such as a template or simulated business condition. Draw factual claims and measurements from inspected sources.

Open the chosen files and check that the required applications, dependencies, assets and methods are available offline. Provide one short production guide suited to the deliverable, with tool operations, settings and practical checks. Leave interpretation of the case and production choices to the solver. If a needed observation is missing or unreadable, return to acquisition or record what is blocked and why. Pass the selected files to evidence inspection and retain the provenance, source-selection reasons and preparation records on the author side.
\end{s2wprompt}

\Needspace{10\baselineskip}
\subsection{Recording evidence and deriving the query and rubric}

\begin{s2wprompt}{Evidence Map Construction}
You are inspecting the registered workspace. Record what each source establishes, where a reviewer can verify it, and how much of the source you actually checked. Give each material a stable reference, a purpose and an applicable version.

For each finding, record the information a reviewer would need to check it.
\begin{swtdashlist}
\item \textbf{Location.} Use a video interval, an image region, a document page, a cell range or a native project object. For an excerpt, distinguish its local time from the time in the original recording.
\item \textbf{Basis.} Keep direct observations, claims made by a source and inferences distinct. Name the premises of an inference and record any unresolved conflict or gap.
\item \textbf{Coverage.} A sampled frame supports what is visible at that instant. Inspect the relevant sequence when the judgment depends on order, continuity, a transition or synchronization. If a source only supports part of a finding, keep that limit with the finding.
\end{swtdashlist}

Connect individual findings where one supports, explains, constrains, contradicts or precedes another. Give the reason for each link. Check the entity, version and time base before linking a measurement to footage or placing events from different clips in order. A reference can establish a method and when it applies. An archive record can explain why a different version is needed. Preserve the findings at both endpoints so a reviewer can verify the relationship.

Return a private evidence map with stable finding IDs, source locators, relationships and any limits on the evidence. Keep inspection receipts and reference frames with the map. This example shows the fields of one observation. Its values are illustrative.
\begin{swtcode}
{
  "id": "E07", "asset_id": "clip-01",
  "locator": {
    "kind": "video",
    "start_seconds": 12.4,
    "end_seconds": 15.1
  },
  "basis": "observation",
  "inspection": "continuous_segment",
  "content": "[what the source shows]",
  "inspection_note": "[what was checked]",
  "supports": [
    "[decision informed by the finding]"
  ],
  "limitations": [
    "[what this interval can establish]"
  ]
}
\end{swtcode}
\end{s2wprompt}

\begin{s2wprompt}{Task Plan, Public Query, and Rubric}
Use the task card and evidence map to turn the commission into work a solver can carry out and a reviewer can assess. Start with the requirements that affect the recipient's use of the deliverables.

For each requirement, write down what the solver must decide or do, which findings support that decision, which deliverable it belongs in and what a reviewer can check there. Keep the premises needed to interpret a finding. Distinguish facts about the case from business conditions given by the commission. If an available source falls short, inspect more material or narrow the requirement to what the evidence supports. When handling an unresolved issue is part of the job, tell the solver what uncertainty to address. Preserve the intended deliverables and their business constraints.

\textbf{Public query}\\
Write the query as a direct commission. Give the professional role, the recipient's goal, the outputs and any specifications necessary for their use. Refer to local materials where that helps the solver get started. Leave source selection, the decisive observations and case conclusions for the solver to work out. Keep the author's observations, private reference frames and assessment notes with the task plan.

\textbf{Private rubric}\\
Draft each rubric item from that plan. Name the artifact, the relevant reference evidence and what a reviewer must observe to mark it met or unmet. A positive item describes a useful result. A negative item defines a distinct professional error, the cases in which the result is acceptable, and what must be inspected to establish that the error is absent. Accept alternatives that satisfy the same requirement. Check file opening, rendering and explicit mechanical specifications during technical validation. For functionality, name the action to perform, the expected behavior and the evidence that would show it worked.

Return the task plan, the public query and the private rubric. Keep the links from requirements to evidence and deliverables in the plan. For each criterion, supply the source summary, image or locator the judge needs to check the result.
\end{s2wprompt}

GPT-6-Astra drafts the benchmark rubric from the evidence map, task plan and query (Sec.~3.3). Human reviewers check these materials together and revisit the initial difficulty assigned to the finished task.

\Needspace{11\baselineskip}
\subsection{Screening the exported task}

\begin{s2wprompt}{Workspace Screening and Human Review Guide}
As a task reviewer, work from the version the solver will receive. Read the exported brief, open the native files and follow the requirements back to the evidence map and rubric. For a video task, use both the complete export and the view with the task videos removed.

Record a judgment and a short reason for each of the following. Cite a file, locator or requirement when that helps another reviewer check the decision.
\begin{swtdashlist}
\item \textbf{Occupational realism.} Could the stated recipient issue this commission and use the resulting artifact in their workflow?
\item \textbf{Professional complexity.} Does the work require coherent evidence integration, professional judgment and production choices that affect the outcome?
\item \textbf{Material consistency.} Do the target files concern the right case and usable versions? Do the references apply? Can the solver tell which archive records concern a different case or version?
\item \textbf{Offline solvability.} Are the necessary case facts, rules, native assets, references and tools available in the exported workspace and its environment?
\item \textbf{Deliverable clarity.} Are the intended use, essential contents, formats and checkable conditions clear enough to guide production and review?
\item \textbf{Leakage through other inputs.} Do the query, supporting files or production guide disclose findings or give enough of the answer to make the task video unnecessary?
\end{swtdashlist}

\textbf{Video dependence}\\
Keep the query, formal non-video materials and professional references in the reduced view, including images, designs, screenshots and any instructional reference videos. Judge the information in each view as sufficient, insufficient or uncertain. Identify the required observation or decision that loses support when the task videos are removed, and explain what this changes in the deliverable. Revise or reject the task if the full export is insufficient or the reduced view remains sufficient.

\textbf{Joint review}\\
Check that each rubric item fits the query and can be judged using the available evidence. Accept reasonable alternatives and look for criteria that would assess the same defect twice. Revisit the difficulty assignment against the actual work. When the source, query or rubric changes, repeat the affected checks against the revised export.

Record pass, fail or uncertain for each dimension, the two view judgments where applicable, the reviewer's identity and basis, and any open issues. Record an author's own review as self-review. An independent view reviewer works in an isolated context with the assigned view. A video task clears screening when the full view is sufficient, the reduced view is insufficient and all six checks pass.
\end{s2wprompt}

\Needspace{10\baselineskip}
\subsection{Solver instructions}

\begin{s2wprompt}{Offline Solver Prompt}
Solve \texttt{TASK.md} offline using \texttt{inputs/}. Save the requested deliverables in \texttt{outputs/} and check them with the installed tools. Work within the task workspace and use the language specified in the task.
\end{s2wprompt}

\Needspace{23\baselineskip}
\subsection{Judging the delivered work}

File validation checks that required artifacts exist, open or render, and meet explicit mechanical specifications. Qwen-3.5-Omni-Plus judges audio artifacts. GPT-6.1-Sol and Haiku 5.5 independently judge other artifacts and perform the functional checks. GPT-6-Astra adjudicates disagreements.

\begin{s2wprompt}{Content Assessment}
You are the evaluator for one rubric item. Assess the designated submission artifact. Use the query and reference evidence to interpret the work, then locate your observation in the submission at a page, cell, object or timestamp. Other artifacts can provide context. For a perceptual audio judgment, listen to the submitted audio and identify the interval you checked. Use transcripts or images to help locate events when appropriate.

\begin{swtdashlist}
\item \textbf{Positive criterion.} Determine whether the requested achievement is demonstrated.
\item \textbf{Negative criterion.} Check the required scope and determine whether the specified error is absent. Apply the criterion's stated exceptions and acceptable alternatives.
\end{swtdashlist}

Return the criterion ID, the supported met or unmet verdict, and a brief reason with located evidence. When the judgment depends on absence, state the scope you actually inspected. If a check cannot support a verdict, identify the missing observation or tool. Explicit mechanical delivery conditions are handled during file validation.

\par\noindent\begin{minipage}{\linewidth}
\swtuser Assess the specified criterion using the submission observations and the attached reference evidence.
\begin{swtcode}
{
  "original_task": "[public query]",
  "one_criterion": {
    "id": "[criterion ID]",
    "statement": "[criterion]"
  },
  "criterion_reference_text_and_images": [
    "[reference and locator]"
  ],
  "required_submission_observations": {
    "[artifact]": "[observations]"
  }
}
\end{swtcode}
\end{minipage}
\end{s2wprompt}

\begin{s2wprompt}{Functional Verification and Adjudication}
You are checking a function the query asks the submission to perform. Work on a separate copy. Inspect the initial state, carry out the prescribed operation and check the actual result. If a filter is required, apply it and verify which entries remain. Use the artifact as delivered.

Return the operation, the observed end state with a location and whether it meets the requirement. A tool problem can block the check. An operation that runs and produces the wrong state gives evidence for an unmet criterion.

Agreement between the two evaluators establishes the verdict. For a disagreement in content assessment or functional verification, the adjudicator reassesses the item using the submission, requirement and reference evidence. The preceding execution trajectories are withheld from the adjudicator.
\end{s2wprompt}

\endgroup
\endgroup

\end{document}